\pdfoutput=1
\documentclass[11pt]{article}
\usepackage[preprint]{acl} 

\usepackage{times}
\usepackage{latexsym}
\usepackage[T1]{fontenc}
\usepackage[utf8]{inputenc}
\usepackage{microtype}
\usepackage{inconsolata}

\usepackage{amsmath,amsthm,amssymb,mathtools}
\usepackage{booktabs}
\usepackage{multirow}
\usepackage{graphicx}
\usepackage{enumitem}
\usepackage{placeins}

\newtheorem{theorem}{Theorem}

\newcommand{\Audit}{\mbox{\textsc{MM-MemAudit}}}
\newcommand{\CFour}{\mbox{\textsc{C4-Diag}}}

\newcommand{\LiteReopen}{\mbox{\textsc{LiteReopen}}}

\newcommand{\TextRAG}{\mbox{\texttt{Text-RAG}}}
\newcommand{\AMEM}{\mbox{\texttt{A-MEM}}}
\newcommand{\NoMem}{\mbox{\texttt{No-Mem}}}
\newcommand{\FullCtx}{\mbox{\texttt{FullCtx}}}
\newcommand{\MemGallery}{\mbox{\texttt{Mem-Gallery}}}
\newcommand{\MemLens}{\mbox{\texttt{MemLens}}}
\newcommand{\MemEye}{\mbox{\texttt{MemEye}}}
\newcommand{\WMA}{\mbox{\texttt{WorldMemArena}}}

\newcommand{\Mem}{\mathcal{M}}
\newcommand{\Ctx}{\mathcal{C}}
\newcommand{\Mbase}{\mathcal{M}_{\text{base}}}

\newcommand{\Btok}{B_{\text{tok}}}
\newcommand{\Bimg}{B_{\text{img}}}
\newcommand{\Bstore}{B_{\text{store}}}
\newcommand{\Beff}{B_{\text{eff}}}
\newcommand{\Cwrite}{C_{\text{write}}}
\newcommand{\Cread}{C_{\text{read}}}
\newcommand{\Camort}{C_{\text{amort}}}
\newcommand{\alphavis}{\alpha_{\text{vis}}}

\newcommand{\E}{\mathbb{E}}
\newcommand{\Prb}{\mathbb{P}}
\newcommand{\Ind}{\mathbb{I}}

\newcommand{\FWrite}{F_{\text{Write}}}
\newcommand{\FMaint}{F_{\text{Maint}}}
\newcommand{\FRet}{F_{\text{Ret}}}
\newcommand{\FUse}{F_{\text{Use}}}
\newcommand{\FInt}{F_{\text{Int}}}
\newcommand{\NMG}{\mathrm{NMG}}
\newcommand{\MCG}{\mathrm{MCG}}

\usepackage{xcolor}
\usepackage{colortbl}
\definecolor{oursbg}{HTML}{FBF3D5}
\definecolor{graytxt}{HTML}{555555}
\definecolor{gaincol}{HTML}{2B6E2F}
\definecolor{losscol}{HTML}{9E3B56}
\newcommand{\venue}[1]{{\scriptsize\textcolor{graytxt}{[#1]}}}
\newcommand{\cmark}{\textcolor{gaincol}{\textbf{\checkmark}}}
\newcommand{\pmark}{\textcolor{graytxt}{$\triangle$}}
\newcommand{\xmark}{\textcolor{graytxt}{--}}

\title{What Aggregate Accuracy Hides in Multimodal Agent Memory}

\author{
  Congwen Liang \qquad Quan Zhou \qquad Yaoyu Jiang \qquad Zijun Long\thanks{\normalfont Corresponding author.} \\[3pt]
  {\normalfont Hunan University, Changsha, China} \\[2pt]
  {\normalfont\texttt{\{LDArubyDBU, zquan, yaoyujiang, longzijun\}@hnu.edu.cn}}
}

\begin{document}
\maketitle

\begin{abstract}
A single end-to-end accuracy mean has become the de facto gold standard for multimodal agent memory.
Yet one summary score conflates mismatched setups, cancels opposing answer changes under aligned conditions, and hides errors across storage, retrieval, and reasoning.
Direct inspection of stored textual claims neither generalizes across graphs, layered summaries, and visual pointers nor captures how retrieved images and text interact under bounded budgets.
We introduce \Audit, an intervention-based framework that locates failures by testing how answers change under matched cutoffs and budgets, controlled image loads, and direct ground-truth history.
Evaluating $11$ systems and three open vision-language models across four benchmarks uncovers bottlenecks at every stage.
In storage, once aligned cutoffs and captioners remove ranking reversals, five $8\text{B}$ summarization agents spend $3$--$4\times$ as many write tokens across benchmarks yet fail to beat source-preserving \LiteReopen\ across $20$ comparisons, while raw pointers remain competitive under an $8\text{K}$ online cap.
During retrieval on $8\text{B}$ \WMA, raw frames raise mean accuracy by only $0.6$ percentage points yet flip $20.8\%$ of answers, with $76.5\%$ canceling within subtasks.
Controlled load tests show frames recover visual details but disrupt queries solvable from text alone.
We therefore retrieve images only when text-only answers abstain, invoking images on $21.2\%$ of queries while outperforming text-only and always-image retrieval by $2.8$ and $1.7$ percentage points on $2{,}987$ held-out \WMA\ queries.
Finally, even when we supply completed state-transition histories directly on $8\text{B}$ \WMA, $69\%$--$83\%$ of each system's errors persist.
\Audit\ moves evaluation beyond single-score rankings toward answer-change and ground-truth history checks, guiding systems to preserve raw records, retrieve images selectively, and strengthen state reasoning.
\end{abstract}

\section{Introduction}
\label{sec:intro}

\begin{figure*}[t]
\centering
\includegraphics[width=0.98\textwidth]{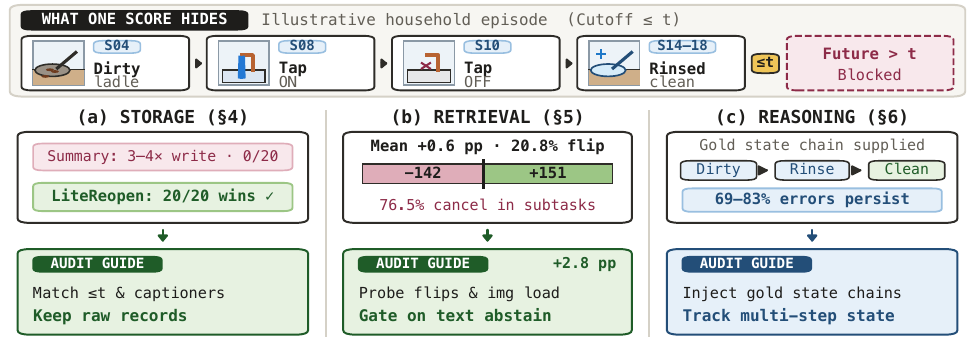}
\caption{\textbf{What one aggregate accuracy score hides across the multimodal memory lifecycle.} The household episode is illustrative; metrics summarize full audits. \textbf{(a)} Protocol leaks mask costly write summarization, whereas under matched cutoffs and captioners \LiteReopen\ wins all $20$ comparisons. \textbf{(b)} A $+0.6\,\mathrm{pp}$ mean gain hides $20.8\%$ correctness flips ($76.5\%$ canceling within subtasks), motivating abstention-gated image retrieval ($+2.8\,\mathrm{pp}$ over text on $2{,}987$ held-out queries). \textbf{(c)} Under pre-cutoff gold state chains, $69\%$--$83\%$ of system errors still persist, isolating multi-session state reasoning limits.}
\label{fig:flip_matrix}
\end{figure*}

Across $297$ multimodal memory architectures and $82$ benchmark records~\citep{guo2026seeing}, a single end-to-end accuracy mean is the de facto gold standard.
As illustrated in Figure~\ref{fig:flip_matrix}, one summary score conflates mismatched setups, cancels opposing answer changes under aligned conditions, and hides errors across storage, retrieval, and reasoning~\citep{irankhah2026ragflip,jha2026what}.
In Figure~\ref{fig:flip_matrix}b, switching from \TextRAG\ to \LiteReopen\ on the same text store on query-time \WMA~\citep{liu2026worldmemarena} adds $0.6$ percentage points ($\mathrm{pp}$) yet flips $20.8\%$ of answers, with $76.5\%$ canceling \emph{within subtasks}.

Existing stage audits miss these blind spots: inspecting stored textual claims~\citep{toma2026beyond,liu2026evalmem} fails across graphs, layered summaries, and visual pointers~\citep{xu2025amem,feng2026m2a,yeo2026universalrag}, while static checks and gold-filtered subsets~\citep{park2025mirage,xia2026oncu} ignore how retrieved images and text interact under bounded budgets.
We introduce \Audit\ in Section~\ref{sec:theory}, an intervention-based framework that tests how answers change under \emph{matched cutoffs and budgets}, \emph{controlled image loads}, and \emph{direct ground-truth history}.
Auditing $11$ systems across \mbox{Qwen3-VL-8B/32B}~\citep{bai2025qwen3vl} and \mbox{InternVL3-8B}~\citep{zhu2025internvl3} on \MemGallery, \MemEye, \MemLens, and \WMA\ links each highlight to a finding:
\begin{itemize}[leftmargin=*,itemsep=0.5pt,topsep=1.5pt]
\item \textbf{Matched Cutoffs and Budgets Expose Summarization Loss (Section~\ref{sec:protocol}).} \Audit\ locks query-time cutoffs, same-VLM captioners, and separate prompt and online caps to score cost per net gain. Removing $11.8\,\mathrm{pp}$ cutoff leaks and caption ranking reversals shows five $8\text{B}$ summarization agents spend $3.0$--$4.2\times$ the write tokens yet win $0$ of $20$ comparisons against \LiteReopen\ at $11.5$--$24.2$ vs.\ $6.4$--$10.6\text{ kTok}$/gain, while $8\text{K}$ online pointers stay competitive.
\item \textbf{Flip and Load Probes Motivate Selective Image Retrieval (Section~\ref{sec:flips}).} \Audit\ pairs within-subtask flip decomposition with unrelated-frame load and solo-readability probes, showing why $76.5\%$--$83.5\%$ of \WMA\ flips cancel: frames add $20.5\,\mathrm{pp}$ on recall yet trigger terse conflict drops in a $26.4\,\mathrm{pp}$ dissociation, while unreadable frames and wording drive modality gaps. Gating on text abstention invokes images on $21.2\%$ of $2{,}987$ held-out queries at $0.68\times$ read cost, cutting cancellation to $4.0\%$ and beating text and always-image retrieval by $2.8$ and $1.7\,\mathrm{pp}$.
\item \textbf{Ground-Truth History Checks Isolate State-Reasoning Limits (Section~\ref{sec:stage_storage}).} Without claim parsing, \Audit\ pairs oracle-store and ground-truth histories in headroom-conserving \CFour, separating $35.3\%$--$53.1\%$ chat write loss and up to $37.7\%$ prior interference on \MemGallery\ from $8\text{B}$ \WMA\ reader limits across $37{,}840$ runs, where $69.2\%$--$82.7\%$ of errors persist even as state chains add $10.4\,\mathrm{pp}$.
\end{itemize}

\Audit\ thus guides system design and community evaluation in Section~\ref{sec:discussion}, directing builders to preserve raw records over lossy summarization, retrieve images selectively on text abstention, and strengthen state reasoning instead of blaming retrieval.
For the community, we replace single-score rankings with an intervention-based audit suite, a unified $11$-system multi-VLM study and selective-gating baseline, with code and anonymized logs to be released.

\section{Related Work and Positioning}
\label{sec:related}

\paragraph{Multimodal Agent Memory Architectures.}
Surveys of $297$ multimodal memory designs~\citep{zhang2024survey,du2025rethinking,hu2025memory,guo2026seeing} contrast summarization agents compressing episodes into facts, graphs, or layered stores~\citep{chhikara2025mem0,xu2025amem,gutierrez2024hipporag,liu2026simplemem,feng2026m2a,huang2026mirix,long2026m3agent,yeo2026worldmm} against source-preserving retrieval over raw records and pointers~\citep{yeo2026universalrag}.
Yet studies vary captioners, cutoffs, and budgets at once, leaving untested whether write-time summarization justifies its token cost or preserves linked raw access under bounded online caps.
\Audit\ closes this gap by locking same-VLM captioning and pre-query cutoffs, separating prompt and online caps, and scoring five summarizers against four retrievers on net gain and cost.

\paragraph{Multimodal Memory Benchmarks.}
Beyond caption-based chat suites~\citep{wu2025longmemeval,maharana2024locomo}, recent benchmarks test chat, long streams, visual detail, and action worlds across \MemGallery, \MemLens, \MemEye, \WMA, and concurrent suites~\citep{bei2026memgallery,ren2026memlens,guo2026memeye,liu2026worldmemarena,tsang2026mosaic,chai2026smmbench,zhong2026dsvmem,liu2026streammembench,yang2025egolife,tang2026dmvbench,wang2026memleak}.
However, standard adapters index post-cutoff turns, collapse opposing query shifts into one mean, and leave unreadable details or textless gold turns unvetted.
We close these gaps across four suites by locking pre-query cutoffs, decomposing within-subtask flips, and pairing solo-readability and state-chain checks.

\paragraph{Diagnostic Audits of Memory and Retrieval.}
Text-only audits compare summarization with RAG, track flips or eviction loss, and probe user-state recovery~\citep{wang2026memdelta,he2026memorytax,irankhah2026ragflip,jha2026what,shen2026eviction,ma2026memaudit}, while oracle-filtered metrics~\citep{park2025mirage,xia2026oncu} condition on solvable subsets and stage audits~\citep{toma2026beyond,liu2026evalmem} parse stored textual claims.
Two multimodal gaps remain: claim parsing fails across graphs, layered summaries, and visual pointers, while static checks and gold-filtered subsets miss multi-image prompt load and drop prior-corrupted queries.
Table~\ref{tab:competitors} positions \Audit, filling both gaps without claim parsing via unrelated-image load probes and \CFour\ headroom-conserving attribution.

\begin{table*}[t]
\centering
\small
\setlength{\tabcolsep}{4.8pt}
\renewcommand{\arraystretch}{0.98}
\resizebox{0.96\textwidth}{!}{%
\begin{tabular}{lcccccc}
\toprule
\textbf{Benchmark or Diagnostic Study} & \textbf{Query-Time} & \textbf{Locked VLM} & \textbf{Lifecycle} & \textbf{Bounded} & \textbf{Within-Subtask} & \textbf{Intervention Stage} \\[-1.5pt]
& \textcolor{graytxt}{\scriptsize Cutoff} & \textcolor{graytxt}{\scriptsize Write = Read} & \textcolor{graytxt}{\scriptsize Write + Read Cost} & \textcolor{graytxt}{\scriptsize Online Cap} & \textcolor{graytxt}{\scriptsize Flip \& Load Probe} & \textcolor{graytxt}{\scriptsize Attribution (\CFour)} \\
\midrule
\multicolumn{7}{l}{\textit{\textbf{Multimodal Agent Memory Benchmarks}}} \\
\textsc{Mem-Gallery}~\venue{ACL'26} / \textsc{MemLens} / \textsc{MemEye} & \xmark & \pmark & \xmark & \xmark & \xmark & \xmark \\
\textsc{MOSAIC}~\venue{ARXIV'26} & \xmark & \pmark & \xmark & \xmark & \xmark & \pmark \\
\textsc{WorldMemArena}~\venue{NEURIPS'26} & \cmark & \pmark & \pmark & \xmark & \xmark & \pmark \\
\midrule
\multicolumn{7}{l}{\textit{\textbf{Memory and Retrieval Diagnostic Audits}}} \\
\textsc{MIRAGE}~\venue{NAACL'25} / \textsc{Xia}~\venue{ARXIV'26} & \xmark & \xmark & \xmark & \xmark & \pmark & \pmark \\
\textsc{MemAudit}~\venue{ARXIV'26} / \textsc{Eviction}~\venue{ARXIV'26} & \pmark & \xmark & \xmark & \pmark & \xmark & \pmark \\
\textsc{Memory Tax}~\venue{ARXIV'26} / \textsc{RAGFlip}~\venue{ARXIV'26} & \pmark & \xmark & \pmark & \xmark & \pmark & \pmark \\
\textsc{EvalMem}~\venue{FINDINGS'26} & \pmark & \xmark & \xmark & \xmark & \xmark & \pmark \\
\rowcolor{oursbg}
\textbf{\textsc{MM-MemAudit} (Ours)} & \cmark & \cmark & \cmark & \cmark & \cmark & \cmark \\
\bottomrule
\end{tabular}%
}
\nocite{wang2026memdelta,he2026memorytax,irankhah2026ragflip,jha2026what,liu2026evalmem,toma2026beyond,tsang2026mosaic,bei2026memgallery,ren2026memlens,guo2026memeye,liu2026worldmemarena,park2025mirage,xia2026oncu,ma2026memaudit,shen2026eviction}
\caption{\textbf{Positioning of \Audit\ against multimodal memory benchmarks and diagnostic audits.} Symbols $\checkmark$, $\triangle$, and -- mark direct operational control, partial or text-only coverage, and absence in each study.}
\label{tab:competitors}
\end{table*}

\section{The \texorpdfstring{\Audit}{MM-MemAudit} Framework}
\label{sec:theory}

\begin{figure*}[t]
\centering
\includegraphics[width=0.98\textwidth]{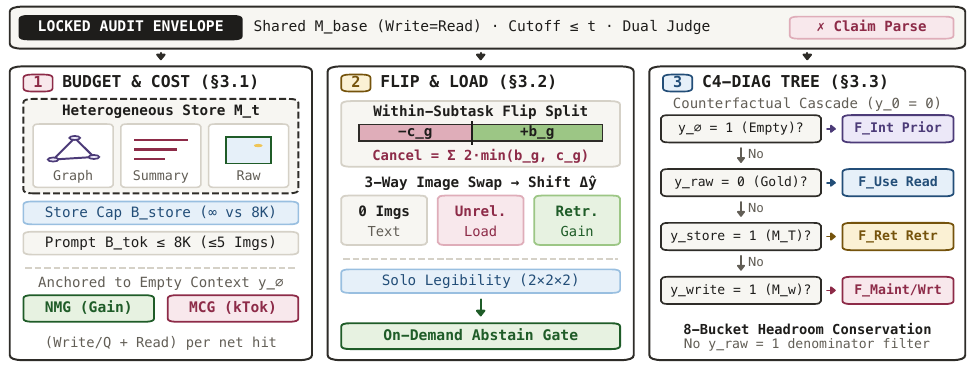}
\caption{\textbf{Overview of the \Audit\ intervention-based audit framework.} Under a shared backbone ($\Mbase$), pre-query cutoffs ($\le t$), and blind dual judges, \Audit\ audits heterogeneous stores without claim parsing via: \textbf{(1)} separated online ($\Bstore$) and prompt ($\Btok$) caps with empty-context-anchored $\NMG$ and $\MCG$; \textbf{(2)} within-subtask flip splits, three-way image swaps, and solo-legibility checks motivating abstention gating; and \textbf{(3)} the \CFour\ cascade isolating $\FInt$, $\FUse$, $\FRet$, and $\FMaint/\FWrite$ without $y_{\mathrm{raw}}{=}1$ filtering.}
\label{fig:protocol}
\end{figure*}

Over an interleaved stream of images, dialogue turns, timestamps, and session IDs, any multimodal memory system processes incoming turns $x_t$ and queries $q$ across three coupled stages,
\begin{equation}
\label{eq:lifecycle}
\begin{aligned}
\Mem_t &= M(W(\Mem_{t-1}, x_t), \Bstore), \\
\Ctx(q) &= R(\Mem_t, q, \Btok, \Bimg), \\
\hat{y} &= U(\Ctx(q), q, \Mbase),
\end{aligned}
\end{equation}
where write $W$ and maintenance $M$ update $\Mem_t$ under online cap $\Bstore$, retriever $R$ selects $\Ctx(q)$ under prompt caps $(\Btok, \Bimg)$, and reader $U$ answers with $\Mbase$. Static claim parsers fail here: $\Mem_t$ spans graphs, summaries, and pointers, while errors also arise when $R$ and $U$ pack images with text. In Figure~\ref{fig:protocol}, \Audit\ peels confounds before internal limits via three interventions: locking cutoffs, budgets, and net-gain cost for storage in Section~\ref{sec:protocol}; probing subtask flips and image loads for retrieval in Section~\ref{sec:flips}; and cascading gold and snapshot histories for reasoning in Section~\ref{sec:stage_storage}.

\subsection{Matched Cutoffs, Separated Budgets, and Lifecycle Cost}
\label{sec:envelope}
\label{eq:envelope}
\label{sec:reference_floor}

Mismatched setups distort rankings when systems import external captions, index post-query turns, or conflate prompt limits with persistent storage. First, \Audit\ locks a shared envelope---writing all visual notes with $\Mbase$, restricting history to pre-query sessions, and fixing \texttt{BGE-M3}~\citep{chen2024bgem3} and \texttt{Qwen3-VL-Emb-8B}~\citep{li2026qwen3vlemb} retrievers under blind dual judges in Appendices~\ref{app:dual_judge} and~\ref{app:repro}---to remove caption subsidies and future crowding. Second, separating prompt capacity from complete-state storage keeps layered summarizers from hiding unbounded raw archives: for text $\Ctx_{\mathrm{txt}}$, $K \le \Bimg = 5$ images $\{r_j\}_{j=1}^{K}$ with native patch tokens $\alphavis(r_j)$, and template $T_{\mathrm{tpl}}(q)$, prompt size satisfies $\Btok = 8{,}192$,
\begin{equation}
\label{eq:iso_token}
\begin{aligned}
\Beff(\Ctx, q) &= T_{\text{txt}}(\Ctx_{\text{txt}}) + \textstyle\sum_{j=1}^{K} \alphavis(r_j) \\
&\quad + T_{\text{tpl}}(q) \le \Btok,
\end{aligned}
\end{equation}
whereas $\Bstore$ bounds active text, dereferenceable raw turns, and unique reachable images in Appendix~\ref{app:online_legacy}. Third, to price write summarization with read tokens and strip out guessing, anchoring amortized cost $\Camort(Q) = \Cwrite/Q + \Cread$ over $Q$ queries and $y_0 \in \{0,1\}$ to empty-context $y_\varnothing$ of cost $\Camort(\varnothing)$ defines \emph{normalized net memory gain} ($\NMG$; \citealp{hake1998interactive}) and \emph{marginal cost per net gain} ($\MCG$) in $\text{kTok}$/gain in Appendix~\ref{app:proofs},
\begin{equation}
\label{eq:amort}
\begin{aligned}
\NMG &= \frac{\Prb(y_0{=}1) - \Prb(y_\varnothing{=}1)}{1 - \Prb(y_\varnothing{=}1)}, \\
\MCG &= \frac{\Camort(Q) - \Camort(\varnothing)}{10^3\big(\Prb(y_0{=}1) - \Prb(y_\varnothing{=}1)\big)}.
\end{aligned}
\end{equation}

\subsection{Answer-Flip and Controlled Image-Load Tests}
\label{sec:flip_method}

Even under matched budgets, overall and subtask means record only net shifts. First, when two retrieval settings yield $b_g$ improved and $c_g$ regressed answers in subtask $g$, subtask accuracy reflects $b_g - c_g$ while hiding $\sum_g 2\min(b_g, c_g)$ within-subtask flips in Appendix~\ref{app:robustness}, testing whether per-subtask routing can separate helpful from harmful frames. Second, comparing text-only input against retrieved frames and matched unrelated frames isolates multi-image prompt disruption from visual detail recovery. Third, pre-testing solo-modality readability before crossing latest-state modality, explicit or neutral update wording, and prompt order in a $2 \times 2 \times 2$ factorial keeps unreadable details from masquerading as modality bias. These probes motivate Section~\ref{sec:flips}'s selective gate on text abstention.

\subsection{Direct Ground-Truth History and \texorpdfstring{\CFour}{C4-Diag} Stage Attribution}
\label{sec:c4_theory}
\label{thm:c4}

Without inspecting stored textual claims~\citep{toma2026beyond}, \Audit\ traces errors ($y_0{=}0$) across stages via a four-step counterfactual cascade (\CFour) in Appendix~\ref{app:proofs}, following Figure~\ref{fig:protocol} top to bottom with $\Mbase$ and dual judges fixed. First, empty-context $y_\varnothing{=}1$ isolates prior interference $\FInt$ where retrieval corrupts zero-memory hits, preserving Theorem~\ref{thm:conservation}'s eight-bucket ledger in Table~\ref{tab:mece} without biased $y_{\mathrm{raw}}{=}1$ filtering. Second, direct ground-truth history $y_{\mathrm{raw}}$ with up to eight gold images within $\Btok$ isolates reader limits $\FUse$ when $y_{\mathrm{raw}}{=}0$, expanding textless gold turns into multi-turn state-transition chains so sparse annotations do not inflate $\FUse$. Third, on gold-solvable errors, answer-blind oracle recovery on final store $\Mem_T$ ($y_{\mathrm{store}}{=}1$) marks retrieval misses $\FRet$. Fourth, post-write snapshot $\Mem_{\mathrm{write}}$ ($y_{\mathrm{write}}{=}1$) separates maintenance loss $\FMaint$ from write omission $\FWrite$.

\subsection{Benchmarks, 11 Systems, and Open VLMs}
\label{sec:audit_setup}

To stress-test all stages across memory demands, we audit $11$ systems on chat in \MemGallery~\citep{bei2026memgallery}, visual detail in \MemEye~\citep{guo2026memeye}, long streams in \MemLens-32K/128K~\citep{ren2026memlens}, and dynamic worlds in \WMA~\citep{liu2026worldmemarena}, plus $56$ held-out \WMA\ histories. Open-weight backbones enable exact visual-token accounting on \texttt{Qwen3-VL-8B}, with \texttt{Qwen3-VL-32B}~\citep{bai2025qwen3vl} and \texttt{InternVL3-8B}~\citep{zhu2025internvl3} checks in Appendix~\ref{app:repro}. We contrast five write-time summarizers---fact stores \texttt{Mem0} and \texttt{SimpleMem}, graph \AMEM, dual-layer \texttt{M2A}, and multi-agent \texttt{MIRIX-2.0}, denoted \texttt{MIRIX}---against four source-preserving retrievers, namely zero-write \texttt{UniversalRAG} and \texttt{MuRAG}~\citep{chen2022murag}, note-indexed \TextRAG, and \LiteReopen\ attaching up to $\Bimg$ SigLIP-deduplicated frames~\citep{zhai2023siglip} on the \TextRAG\ store, plus \NoMem\ and $\le 8\text{K}$-clipped \FullCtx.

\section{Auditing Memory Storage}
\label{sec:protocol}

\subsection{Aligned Cutoffs and Captioners Remove Ranking Reversals}
\label{sec:confounds}

\begin{table*}[t]
\centering
\small
\setlength{\tabcolsep}{7.6pt}
\renewcommand{\arraystretch}{1.00}
\resizebox{0.96\textwidth}{!}{%
\begin{tabular}{l@{\hspace{12pt}}ccc@{\hspace{12pt}}cc@{\hspace{12pt}}c}
\toprule
\multirow{2}{*}{\textbf{System (32B \textsc{Qwen3-VL})}} & \multicolumn{3}{c@{\hspace{12pt}}}{\textbf{All Checkpoints (1,411 Queries)}} & \multicolumn{2}{c@{\hspace{12pt}}}{\textbf{Checkpoint Split}} & \multirow{2}{*}{\textbf{$\Delta$ vs.\ Lite}} \\
\cmidrule(lr){2-4} \cmidrule(lr){5-6}
& \textbf{Offline Full} & \textbf{Query Cutoff} & \textbf{Cutoff $\Delta$} & \textbf{Interm.\ {\scriptsize\textcolor{graytxt}{(1,130)}}} & \textbf{Final {\scriptsize\textcolor{graytxt}{(281)}}} & \\
\midrule
\multicolumn{7}{l}{\textit{\textbf{Source-Preserving Retrievers and Context Window}}} \\
\textsc{MuRAG} & 40.7 & \textbf{43.9} & $+3.3$ & \textbf{45.0} & 39.9 & $+1.5$ \\
\rowcolor{oursbg}
\textsc{FullCtx} {\scriptsize\textcolor{graytxt}{(Rank 5 $\to$ 2, $A{\land}B$)}} & 31.9 & 43.7 & \textcolor{gaincol}{$\mathbf{+11.8}$} & 43.8 & \textbf{43.1} & $+1.2$ \\
\textsc{LiteReopen} & 39.4 & 42.5 & $+3.0$ & 42.5 & 42.3 & \textcolor{graytxt}{Ref.} \\
\textsc{Text-RAG} & 36.2 & 39.6 & $+3.4$ & 40.9 & 34.5 & $-2.8$ \\
\midrule
\multicolumn{7}{l}{\textit{\textbf{Summarization Agents}}} \\
\textsc{M2A}~\venue{ARXIV'26} & 34.9 & 39.5 & $+4.6$ & 40.6 & 34.9 & $-3.0$ \\
\textsc{A-MEM}~\venue{NEURIPS'25} & 30.4 & 31.3 & $+0.9$ & 31.7 & 29.5 & \textcolor{losscol}{$-11.2^*$} \\
\textsc{Mem0}~\venue{ECAI'25} & 23.9 & 26.9 & $+3.0$ & 27.9 & 22.8 & \textcolor{losscol}{$-15.6^*$} \\
\midrule
\textcolor{graytxt}{\textit{No-Mem Lower Bound}} & \textcolor{graytxt}{\textit{2.3}} & \textcolor{graytxt}{\textit{2.3}} & \textcolor{graytxt}{\textit{0.0}} & \textcolor{graytxt}{\textit{2.5}} & \textcolor{graytxt}{\textit{1.8}} & \textcolor{graytxt}{\textit{$-$40.1$^*$}} \\
\bottomrule
\end{tabular}%
}
\caption{\textbf{Removing future-turn leakage on $32\text{B}$ \textsc{WorldMemArena} (accuracy \%).} Enforcing query-time cutoffs lifts \textsc{FullCtx} by $+11.8\,\mathrm{pp}$ ($+3$ ranks under every judge rule; Table~\ref{tab:app_dual_judge}) by recovering pre-cutoff context on intermediate queries, while summarization agents trail source-preserving retrieval ($^*$Holm $p < 0.001$).}
\label{tab:wma_32b_cp}
\end{table*}

\begin{figure*}[t]
\centering
\includegraphics[width=0.98\textwidth]{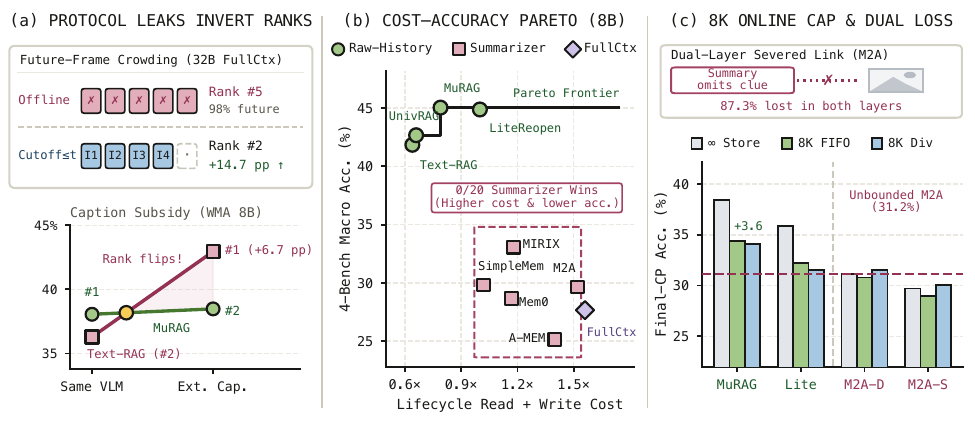}
\caption{\textbf{Auditing memory storage across protocol leaks, lifecycle cost, and bounded online retention.} \textbf{(a)} Enforcing query-time session cutoffs clears $98\%$ future-frame crowding on intermediate $32\text{B}$ \textsc{Full-Context} queries and lifts rank $\#5$ to $\#2$, while external captioners invert \textsc{MuRAG} and \textsc{Text-RAG} by $6.7\,\mathrm{pp}$. \textbf{(b)} Across four aligned $8\text{B}$ benchmarks, raw-history retrievers strictly dominate all five write-time summarizers with $0/20$ summarizer wins in macro accuracy and lifecycle token cost. \textbf{(c)} Omitted upper-layer summaries sever raw links in $87.3\%$ of \textsc{M2A} write failures, whereas $8\text{K}$-bounded raw retention surpasses unbounded dual-layer \textsc{M2A}.}
\label{fig:protocol_cost}
\end{figure*}

Applying Section~\ref{sec:envelope}'s cutoff and captioner controls shows that mismatched setups make write-time summarization appear competitive through two protocol leaks penalizing raw history while subsidizing text stores. First, indexing full transcripts offline floods recency windows with post-query sessions, filling $98.0\%$ of visual slots on intermediate $32\text{B}$ \WMA\ queries and suppressing gold-image inclusion from $91.9\%$ down to $6.4\%$. In Table~\ref{tab:wma_32b_cp}, enforcing query-time cutoffs lifts \FullCtx\ by $+11.8\,\mathrm{pp}$ overall and three leaderboard ranks across every judge rule, driven by a $+14.7\,\mathrm{pp}$ surge on intermediate queries in Figure~\ref{fig:protocol_cost}a that matches \texttt{MuRAG} and \LiteReopen. Second, dataset-bundled external captions in Table~\ref{tab:app_cap_2x2} selectively subsidize text-note and summarization pipelines while leaving direct multimodal indexing unchanged, shifting accuracy by $-4.2$ to $+10.2\,\mathrm{pp}$ and inverting rankings by lifting \TextRAG\ $+6.7\,\mathrm{pp}$ past \texttt{MuRAG} on $8\text{B}$ \WMA\ ($p{=}0.001$) and flipping \texttt{M2A} past \TextRAG\ on \MemEye.

\subsection{Source-Preserving vs.\ Summarization Agents}
\label{sec:audit_8b}

\begin{table*}[t]
\centering
\small
\setlength{\tabcolsep}{3.8pt}
\renewcommand{\arraystretch}{1.00}
\resizebox{0.97\textwidth}{!}{%
\begin{tabular}{l@{\hspace{7pt}}ccccc@{\hspace{8pt}}cccc@{\hspace{8pt}}ccc}
\toprule
\multirow{2}{*}{\textbf{System (8B Matched)}} & \textbf{MemGal.} & \textbf{MemEye} & \textbf{ML-32K} & \textbf{ML-128K} & \textbf{WMA} & \multicolumn{4}{c@{\hspace{8pt}}}{\textbf{Accuracy \& Net Gain (\%)}} & \multicolumn{3}{c}{\textbf{Lifecycle Cost}} \\
\cmidrule(lr){7-10} \cmidrule(lr){11-13}
& \textcolor{graytxt}{\scriptsize 1,560} & \textcolor{graytxt}{\scriptsize 638} & \textcolor{graytxt}{\scriptsize 175} & \textcolor{graytxt}{\scriptsize 175} & \textcolor{graytxt}{\scriptsize 1,411} & \textbf{Macro} & \textbf{Micro} & \textbf{$\NMG$} & \textbf{$\Delta$ Lite} & \textbf{Write} & \textbf{Total} & \textbf{$\MCG$} \\
\midrule
\multicolumn{13}{l}{\textit{\textbf{Boundary References}}} \\
\textcolor{graytxt}{\textit{No-Mem}} & \textcolor{graytxt}{\textit{13.1}} & \textcolor{graytxt}{\textit{4.1}} & \textcolor{graytxt}{\textit{11.4}} & \textcolor{graytxt}{\textit{11.4}} & \textcolor{graytxt}{\textit{2.3}} & \textcolor{graytxt}{\textit{7.7}} & \textcolor{graytxt}{\textit{7.5}} & \textcolor{graytxt}{\textit{0.0}} & \textcolor{graytxt}{\textit{$-$37.7}} & \textcolor{graytxt}{\textit{0.0$\times$}} & \textcolor{graytxt}{\textit{0.04$\times$}} & \textcolor{graytxt}{\textit{--}} \\
\textsc{FullCtx} {\scriptsize\textcolor{graytxt}{($\le 8\text{K}$)}} & 29.6 & 24.1 & 21.1 & 13.7 & 35.8 & 27.7 & 30.6 & 21.3 & \textcolor{losscol}{$-14.6$} & $0.0\times$ & $1.56\times$ & $30.5$ \\
\midrule
\multicolumn{13}{l}{\textit{\textbf{Summarization Agents (0/20 Benchmark Wins)}}} \\
\textsc{A-MEM}~\venue{NEURIPS'25} & 30.0 & 22.7 & 20.0 & 18.9 & 27.7 & 25.1 & 27.5 & 18.7 & \textcolor{losscol}{$-17.7$} & $4.2\times$ & $1.40\times$ & $20.2$ \\
\textsc{M2A}~\venue{ARXIV'26} & 24.0 & 33.2 & 29.7 & 28.0 & 31.6 & 29.6 & 28.7 & 23.4 & \textcolor{losscol}{$-16.5$} & $3.0\times$ & $1.52\times$ & $24.2$ \\
\textsc{Mem0}~\venue{ECAI'25} & 34.7 & 29.0 & 27.4 & 24.0 & 23.6 & 28.7 & 29.3 & 22.7 & \textcolor{losscol}{$-15.9$} & $4.1\times$ & $1.17\times$ & $13.5$ \\
\textsc{SimpleMem}~\venue{ICML'26} & 33.1 & 34.3 & 20.0 & \xmark & 31.9 & 29.8 & 32.2 & 23.6 & \textcolor{losscol}{$-12.9$} & $3.1\times$ & $1.02\times$ & $11.5$ \\
\textsc{MIRIX}~\venue{ARXIV'26} & 37.3 & 32.0 & 35.4 & \xmark & 27.6 & 33.1 & 32.7 & 27.5 & \textcolor{losscol}{$-12.4$} & $3.1\times$ & $1.18\times$ & $14.7$ \\
\midrule
\multicolumn{13}{l}{\textit{\textbf{Source-Preserving Retrievers (Zero LLM Summarization)}}} \\
\textsc{Text-RAG} & \textbf{53.7} & 38.6 & 38.9 & 34.3 & 36.3 & 41.9 & 44.0 & 37.1 & $-1.2$ & $1.0\times$ & $\mathbf{0.64\times}$ & $\mathbf{6.4}$ \\
\textsc{UniversalRAG}~\venue{ACL'26} & 52.4 & 39.7 & 41.1 & \xmark & 37.5 & 42.7 & 44.2 & 38.0 & $-1.0$ & $\mathbf{0.0\times}$ & $0.66\times$ & $7.3$ \\
\rowcolor{oursbg}
\textsc{LiteReopen} & 51.6 & \textbf{48.1} & 42.9 & 38.3 & 36.9 & 44.9 & 45.1 & 40.3 & \textcolor{graytxt}{Ref.} & $1.0\times$ & $1.00\times$ & $10.6$ \\
\rowcolor{oursbg}
\textsc{MuRAG} & 51.9 & 46.2 & \textbf{44.0} & \textbf{40.6} & \textbf{38.1} & \textbf{45.0} & \textbf{45.4} & \textbf{40.5} & \textcolor{gaincol}{$\mathbf{+0.3}$} & $\mathbf{0.0\times}$ & $0.79\times$ & $8.6$ \\
\bottomrule
\end{tabular}%
}
\nocite{chhikara2025mem0,xu2025amem,liu2026simplemem,yeo2026universalrag,feng2026m2a,huang2026mirix}
\caption{\textbf{Matched $8\text{B}$ storage audit across four benchmarks under strict $8{,}192$-token and $5$-image prompt caps.} \textbf{Macro} and \textbf{$\NMG$} weight four core splits equally while \textbf{Micro} and \textbf{$\MCG$} ($\text{kTok}$/net gain over \NoMem) pool $3{,}784$ core queries; token multiples are macro vs.\ \textsc{LiteReopen} (Tables~\ref{tab:app_native}, \ref{tab:app_token_costs}). All five summarization agents win $0/20$ comparisons at higher $\MCG$ than every retriever.}
\label{tab:main_8b}
\end{table*}

Once cutoffs and captioners are aligned under matched prompt caps in Table~\ref{tab:main_8b} and Figure~\ref{fig:protocol_cost}b, all five $8\text{B}$ summarization agents win $0$ of $20$ comparisons against \LiteReopen, with $18$ of $20$ significant at cluster $p < 0.05$ in Table~\ref{tab:app_stream}; Table~\ref{tab:app_robust} confirms this gap across judge rules, prompt styles, seeds, $32\text{B}$, and \mbox{InternVL3-8B} ($\tau{=}0.71$). Although summarization reduces query-time read tokens, its $3.0$--$4.2\times$ macro write overhead in Table~\ref{tab:app_token_costs} yields strictly worse lifecycle efficiency, as source-preserving retrievers raise $\NMG$ from $18.7\%$--$27.5\%$ to $37.1\%$--$40.5\%$ while cutting $\MCG$ from $11.5$--$24.2$ to $6.4$--$10.6\text{ kTok}$/gain. Compressing episodes before future queries are known prematurely discards fine-grained attributes and visual cues that raw indices retain at lower total cost.

\subsection{Layered Provenance and \texorpdfstring{$8\text{K}$}{8K} Online Caps}
\label{sec:online_storage}

Pairing upper-layer summaries with raw pointers introduces a provenance Catch-22, since omitting an entity from the summary layer severs retrieval links back to its underlying raw turn. Automated $32\text{B}$ archive audits across $200$ stratified $\FWrite$ failures on \MemGallery\ and \MemEye\ (Figure~\ref{fig:protocol_cost}c, Table~\ref{tab:app_fwrite}) find clues absent from both layers in $48.4\%$ of cases overall and $87.3\%$ in dual-layer \texttt{M2A}, where raw pointers rescue only $2$ of $40$ write misses. Even under hard $\Bstore = 8{,}192$-token online streaming across $26$ \WMA\ histories in Table~\ref{tab:online_26}, raw retention in \texttt{MuRAG} and \LiteReopen\ reaches $34.4\%$ and $32.2\%$ versus $30.8\%$ for \texttt{M2A} under FIFO, and $34.1\%$ and $31.5\%$ versus $31.5\%$ under diversity-temporal eviction; notably, $8\text{K}$ \texttt{MuRAG} at $34.4\%$ outperforms unbounded \texttt{M2A} at $31.2\%$ despite its $65.1\text{K}$-token peak store. Yet Table~\ref{tab:main_8b} exposes a retrieval puzzle on \WMA, where attaching raw frames in \LiteReopen\ lifts mean accuracy over \TextRAG\ by only $0.6\,\mathrm{pp}$.

\section{Auditing Evidence Retrieval}
\label{sec:flips}

\begin{figure*}[t]
\centering
\includegraphics[width=0.98\textwidth]{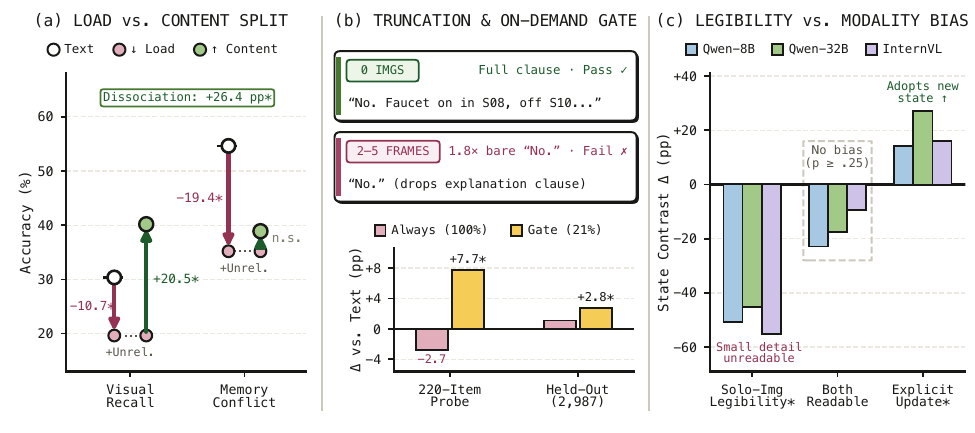}
\caption{\textbf{Auditing evidence retrieval across image-load controls, reply truncation, and visual legibility.} \textbf{(a)} Matched unrelated-image substitution separates generic multi-image prompt load from genuine visual content gain across visual recall and memory conflict with a $+26.4\,\mathrm{pp}$ double dissociation. \textbf{(b)} Attaching two to five frames raises bare ``No.'' replies $1.8\times$ that drop explanation clauses, whereas abstention-gated image retrieval on $21\%$ of queries lifts accuracy over text-only retrieval by $+7.7$ and $+2.8\,\mathrm{pp}$ across the $220$-item probe and $2{,}987$ held-out queries. \textbf{(c)} Three-backbone conflict probes trace apparent text dominance to small-detail image legibility and update wording rather than inherent modality bias, reaching $p \ge 0.25$ when both modalities are readable.}
\label{fig:conflict_mech}
\end{figure*}

\begin{figure*}[t]
\centering
\includegraphics[width=0.98\textwidth]{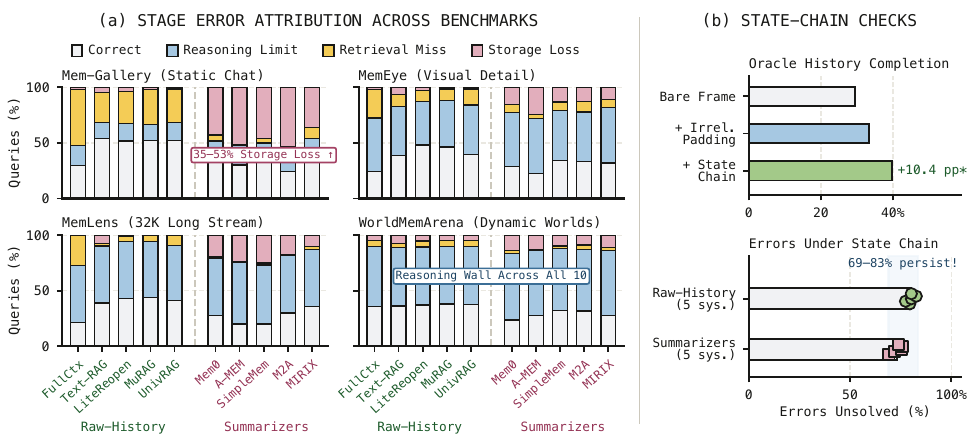}
\caption{\textbf{Auditing multi-session reasoning via counterfactual stage attribution.} \textbf{(a)} Stage-wise outcomes across four benchmarks contrast storage and retrieval losses on chat lookup against a dominant reasoning wall across the ten active systems on dynamic \WMA. \textbf{(b)} Completing bare frames into state chains lifts ground-truth accuracy by $+10.4\,\mathrm{pp}$ ($+6.4\,\mathrm{pp}$ over matched padding), yet $69\%$--$83\%$ of errors persist.}
\label{fig:stage_diag}
\end{figure*}

\subsection{Correctness Flips Cancel Within Subtasks}
\label{sec:subtask_flips}

Decomposing query shifts via Section~\ref{sec:flip_method} resolves this flat mean: in Figure~\ref{fig:flip_matrix}b and Table~\ref{tab:paired_flips}, switching from \TextRAG\ to \LiteReopen\ over the same $8\text{B}$ \WMA\ text store adds a non-significant $0.6\,\mathrm{pp}$ ($p{=}0.63$) yet flips correctness on $20.8\%$ of queries, while \texttt{MuRAG} flips $22.6\%$. Crucially, $76.5\%$ of \LiteReopen\ flips and $70.2\%$ of \texttt{MuRAG} flips cancel \emph{within subtasks}, capping static subtask routing at $39.1\%$, $7.9\,\mathrm{pp}$ below the $47.0\%$ per-query ceiling. Confirmation across $2{,}987$ queries from $56$ held-out \WMA\ histories in Table~\ref{tab:app_flip_decomp} reproduces $19.3\%$ flips with $83.5\%$ within-subtask cancellation, as $+8.2\,\mathrm{pp}$ visual recall gains offset $-4.8\,\mathrm{pp}$ conflict drops with history-weighted divergence $p{=}0.0061$.

\begin{table}[t]
\centering
\small
\setlength{\tabcolsep}{4.2pt}
\renewcommand{\arraystretch}{1.04}
\resizebox{\columnwidth}{!}{%
\begin{tabular}{lcccc}
\toprule
\textbf{Image Switch} & \textbf{Net $\Delta$} & \textbf{Flipped} & \textbf{Cancel} & \textbf{Recall / Conf.} \\[-1.5pt]
\textcolor{graytxt}{\scriptsize vs.\ \textsc{Text-RAG} (8B)} & \textcolor{graytxt}{\scriptsize pp} & \textcolor{graytxt}{\scriptsize \% Queries} & \textcolor{graytxt}{\scriptsize \% Flips} & \textcolor{graytxt}{\scriptsize Subtask $\Delta$ (pp)} \\
\midrule
\multicolumn{5}{l}{\textit{\textbf{Primary Audit Split (27 Histories, 1,411 Queries)}}} \\
\rowcolor{oursbg}
+ \textsc{LiteReopen} & $+0.6$ & 20.8 & \textbf{76.5} & \textcolor{gaincol}{$+14.3$} / \textcolor{losscol}{$-13.9$} \\
+ \textsc{MuRAG} & $+1.8$ & 22.6 & \textbf{70.2} & \textcolor{gaincol}{$+16.1$} / \textcolor{losscol}{$-11.1$} \\
\midrule
\multicolumn{5}{l}{\textit{\textbf{Held-Out Confirmation (56 Histories, 2,987 Queries)}}} \\
\rowcolor{oursbg}
+ \textsc{LiteReopen} & $+1.1$ & 19.3 & \textbf{83.5} & \textcolor{gaincol}{$+8.2$} / \textcolor{losscol}{$-4.8$} \\
\bottomrule
\end{tabular}%
}
\caption{\textbf{Correctness flips on $8\text{B}$ \textsc{WorldMemArena}.} Tiny net shifts hide $19.3\%$--$22.6\%$ flips, $>70\%$ canceling within subtasks (Table~\ref{tab:app_flip_decomp}).}
\label{tab:paired_flips}
\end{table}

\subsection{Controlled Image Loads Motivate Abstention-Gated Image Retrieval}
\label{sec:conflict_probes}

Controlled image-load tests across $220$ \WMA\ visual-recall and conflict queries (Figure~\ref{fig:conflict_mech}a, Table~\ref{tab:app_mc_probe1}) separate perceptual content gain from multi-image prompt disruption. Attaching contemporaneous \emph{unrelated} frames cuts conflict accuracy by $-19.4\,\mathrm{pp}$, whereas replacing them with retrieved frames adds $+20.5\,\mathrm{pp}$ of visual content on recall versus a non-significant $+3.7\,\mathrm{pp}$ on conflict, forming a $+26.4\,\mathrm{pp}$ double dissociation ($p{=}0.0009$). In Figure~\ref{fig:conflict_mech}b, attaching two to five frames shortens conflict replies from $24.7$ to $18.4$ words and raises bare ``No.'' denials $1.8\times$ from $24$ to $43$, keeping true negation polarity while dropping explanation clauses and accounting for $87.1\%$ of inter-judge conflict disagreements. We therefore trigger image retrieval in Table~\ref{tab:app_lazy_gate} only when a text-only pass outputs \texttt{INSUFFICIENT\_EVIDENCE}. Across $2{,}987$ held-out \WMA\ queries, this zero-parameter gate invokes vision on $21.2\%$ of requests at $0.68\times$ read tokens, cutting negative flips from $272$ to $8$ and within-subtask cancellation from $83.5\%$ to $4.0\%$ while outperforming text-only and always-image retrieval by $+2.8$ and $+1.7\,\mathrm{pp}$, alongside $+7.7$/$+10.5\,\mathrm{pp}$ on the $220$-item probe and $+4.6$/$+6.3\,\mathrm{pp}$ on \MemLens-$32\text{K}/128\text{K}$. It likewise preserves text-only accuracy on conversational \MemGallery, whereas forced-choice options on \MemEye\ curb verbal abstention via direct option selection.

\subsection{Image Readability and Update Wording}
\label{sec:legibility_probes}

Beyond multi-image load, apparent text bias on single-image conflicts reflects detail legibility and update phrasing: across $75$ \MemEye\ pairs and three VLMs in Figure~\ref{fig:conflict_mech}c and Table~\ref{tab:app_cf_probe2}, solo-modality pre-tests show single-image readability trailing text by $45.1$ to $55.3\,\mathrm{pp}$, driving $91.9\%$ to $94.6\%$ fallback onto text when fine details are unreadable. Once restricted to pairs where both modalities pass solo readability, modality preference becomes statistically indistinguishable from zero across all three backbones ($p{\ge}0.25$), whereas explicit state-update phrasing lifts latest-state adoption by $+14.1$ to $+27.1\,\mathrm{pp}$. Separating perceptual load and legibility still leaves open how many errors persist when memory loss is removed altogether.

\section{Auditing Multi-Session Reasoning}
\label{sec:stage_storage}

\subsection{Ground-Truth History Stage Attribution}
\label{sec:diagnosis}

Applying Section~\ref{sec:c4_theory}'s \CFour\ cascade across $37{,}840$ runs in Figure~\ref{fig:stage_diag}a and Table~\ref{tab:app_bmva_ledger} separates memory-stage loss and prior interference $\FInt$ from reader limits, uncovering a shift from static chat to dynamic worlds. On conversational \MemGallery\ at $78.7\%$ gold accuracy, memory stages dominate: summarization agents incur $35.3\%$--$53.1\%$ write-omission loss $\FWrite$ versus $4.0\%$ on \LiteReopen, whereas multimodal retrievers concentrate errors in retrieval $\FRet$ and corrupt $36.3\%$--$37.7\%$ of the $204$ prior-correct queries ($74$--$77$ $\FInt$ cases). On visual-detail \MemEye\ and dynamic $8\text{B}$ \WMA, reader failures $\FUse$ under minimal gold history instead dominate across architectures, reaching $50.8\%$--$59.0\%$ on \WMA.

\subsection{Completed State-Transition Histories}
\label{sec:state_chain}

On \WMA, $41.9\%$ of minimal gold sets contain only textless frames and reach $29.4\%$ bare-gold accuracy, so we expand bare turns into completed state-transition histories with up to eight gold images within $\Beff \le 8{,}192$ (Figure~\ref{fig:stage_diag}b, Table~\ref{tab:app_chain_fuse}). State-chain completion lifts ground-truth accuracy by $+10.4\,\mathrm{pp}$ to $39.8\%$, beating matched irrelevant history by $+6.4\,\mathrm{pp}$ and halving cases where retrieved turns beat sparse bare annotations from $266$ to $134$ on \LiteReopen. Taking the $47.6\%$ solvability union of bare turns and state chains recovers $100$ bare-solvable queries dropped under multi-image brevity and avoids single-reference $y_{\mathrm{raw}}{=}1$ filtering bias, which erases $99.1\%$ of the unanswerable \texttt{Memory Boundary} subtask in Table~\ref{tab:app_collider_audit}. Yet $69.2\%$ to $82.7\%$ of errors across all ten active systems still persist, confirming state reasoning as the primary dynamic bottleneck.

\section{Evaluation Standards and Conclusion}
\label{sec:discussion}

\paragraph{Evaluation Standards and Design Guidelines.}
Intervention-based auditing pairs evaluation standards with design guidelines at each stage.
In \emph{storage}, locking pre-query cutoffs, same-VLM captioning, and separated $\Btok$ and $\Bstore$ caps under $\NMG$ and $\MCG$ guides builders to \emph{preserve raw records} over lossy summarization.
In \emph{retrieval}, decomposing within-subtask flips under unrelated-image loads and pre-testing solo readability plus update phrasing guides systems to \emph{retrieve images selectively} on text abstention.
In \emph{reasoning}, auditing eight-bucket headroom conservation (\CFour) under completed state chains rather than $y_{\mathrm{raw}}{=}1$ filtering separates memory loss and $\FInt$ from reader limits, guiding builders to \emph{strengthen state reasoning} instead of blaming retrieval.

\paragraph{Conclusion.}
A single end-to-end accuracy mean conflates mismatched setups, cancels opposing answer changes, and hides errors across storage, retrieval, and reasoning.
Without parsing stored claims across heterogeneous stores, \Audit\ audits $11$ systems and three open VLMs across four benchmarks via answer changes under matched cutoffs and budgets, controlled image loads, and direct ground-truth history.
Moving evaluation beyond single-score rankings, \Audit\ guides systems to preserve raw records, retrieve images selectively, and strengthen state reasoning.

\section*{Limitations}

\Audit\ evaluates fixed multi-session trajectories on open-weight vision-language backbones by design, guaranteeing identical observation histories, exact native visual-token accounting, and strictly paired counterfactuals across all eleven systems.
Decoupling memory evaluation from online policy variance is necessary to attribute errors cleanly across storage, retrieval, and reasoning, while our intervention-based protocol extends directly to live closed-loop rollouts and continuous audio-video streams.
Likewise, we intentionally keep abstention-gated image retrieval and state-chain completion training-free so they verify lifecycle design principles without confounding base-model capacity with auxiliary learned parameters.
Extending selective visual retrieval beyond open-ended verbal abstention to forced-choice formats in Table~\ref{tab:app_lazy_gate} via lightweight learned routers, alongside post-training supervision for multi-session state tracking, offers natural modeling directions that build directly on our audit framework.

\section*{Ethical Considerations}

This study audits publicly released academic benchmarks---\MemGallery~\citep{bei2026memgallery}, \MemEye~\citep{guo2026memeye}, \MemLens~\citep{ren2026memlens}, and \WMA~\citep{liu2026worldmemarena}---and open-weight models strictly for non-commercial research under their respective academic and open-source licenses, without collecting new human-subject data.
Controlled interventions combine synthetic attribute/schedule templates with contemporaneous unrelated-frame and cross-history benchmark turns audited to avoid personally identifiable or offensive content.
We will release evaluation code and anonymized diagnostic logs keyed by upstream IDs (redacting any verbatim personal strings from generated outputs rather than redistributing third-party benchmark images).

\bibliography{references}

\clearpage
\appendix
\raggedbottom
\makeatletter
\@addtoreset{table}{section}
\@addtoreset{figure}{section}
\makeatother
\renewcommand{\thetable}{\Alph{section}\arabic{table}}
\renewcommand{\thefigure}{\Alph{section}\arabic{figure}}
\section{Formal Stage Partition and Lifecycle Cost Derivations}
\label{app:proofs}

\subsection{Protocol Confound Decomposition and Lifecycle Cost Break-Even}
Let $Y(\mathcal{S}, \mathcal{P}) \in \{0, 1\}$ denote per-query correctness for memory system $\mathcal{S}$ evaluated under test protocol $\mathcal{P}$, and let $\mathcal{P}^*$ denote the aligned protocol defined in Section~\ref{sec:envelope}.
For any two systems $\mathcal{S}_1$ and $\mathcal{S}_2$ evaluated under unaligned protocols $\mathcal{P}_1$ and $\mathcal{P}_2$, adding and subtracting their aligned expectations $\E[Y(\mathcal{S}_1, \mathcal{P}^*)]$ and $\E[Y(\mathcal{S}_2, \mathcal{P}^*)]$ yields
\begin{equation}
\label{eq:telescoping}
\begin{aligned}
&\E\big[Y(\mathcal{S}_1, \mathcal{P}_1) - Y(\mathcal{S}_2, \mathcal{P}_2)\big] \\
&\quad = \E\big[Y(\mathcal{S}_1, \mathcal{P}^*) - Y(\mathcal{S}_2, \mathcal{P}^*)\big] \\
&\quad\quad + \Delta_{\text{prot}}(\mathcal{S}_1) - \Delta_{\text{prot}}(\mathcal{S}_2),
\end{aligned}
\end{equation}
where $\Delta_{\text{prot}}(\mathcal{S}_i) = \E[Y(\mathcal{S}_i, \mathcal{P}_i) - Y(\mathcal{S}_i, \mathcal{P}^*)]$ measures the external protocol subsidy absorbed into system $\mathcal{S}_i$'s published score across captioners, temporal cutoffs, and token limits.
Whenever $\Delta_{\text{prot}}(\mathcal{S}_1) - \Delta_{\text{prot}}(\mathcal{S}_2)$ reverses the sign of $\E[Y(\mathcal{S}_1, \mathcal{P}^*) - Y(\mathcal{S}_2, \mathcal{P}^*)]$, unaligned leaderboards invert system rankings.

For amortized lifecycle token cost $\Camort(Q) = \Cwrite / Q + \Cread$ over $Q$ queries per history, write-time summarization system $\mathcal{S}_1$ with $\Delta\Cwrite = \Cwrite(\mathcal{S}_1) - \Cwrite(\mathcal{S}_2) > 0$ achieves lower total cost than source-preserving system $\mathcal{S}_2$ only when
\begin{equation}
\label{eq:breakeven}
\frac{\Cwrite(\mathcal{S}_1) - \Cwrite(\mathcal{S}_2)}{Q} \le \Cread(\mathcal{S}_2) - \Cread(\mathcal{S}_1).
\end{equation}
This defines a break-even query horizon $Q^* = \Delta\Cwrite / \Delta\Cread$ when $\Delta\Cread = \Cread(\mathcal{S}_2) - \Cread(\mathcal{S}_1) > 0$, whereas no finite query volume recovers write-time overhead whenever $\Delta\Cread \le 0$.
Furthermore, writing gross memory gain $g^+ = \Prb(y_\varnothing{=}0, y_0{=}1)$ and prior-interference loss $\ell^- = \Prb(y_\varnothing{=}1, y_0{=}0)$, anchoring accuracy and amortized spend to empty-context outcomes $y_\varnothing$ when $g^+ > \ell^-$ yields reference-invariant \emph{normalized net memory gain} $\NMG$~\citep{hake1998interactive} and \emph{marginal cost per net gain} $\MCG$ in $\text{kTok}$ per net gained answer:
\begin{equation}
\label{eq:nmg_mcg}
\begin{aligned}
\NMG(\mathcal{S}) &= 100 \cdot \frac{g^+ - \ell^-}{\Prb(y_\varnothing{=}0)}, \\
\MCG(\mathcal{S}; Q) &= \frac{\Camort(\mathcal{S}; Q) - \Camort(\varnothing)}{10^3(g^+ - \ell^-)},
\end{aligned}
\end{equation}
where $g^+ - \ell^- = \Prb(y_0{=}1) - \Prb(y_\varnothing{=}1)$.
As a positive affine transformation of aligned accuracy with fixed denominator $\Prb(y_\varnothing{=}0)$, $\NMG(\mathcal{S})$ preserves all within-benchmark system rankings without spurious reversals while removing $2.3\%$--$13.1\%$ cross-benchmark prior-floor subsidies and penalizing $y_\varnothing{=}1 \to y_0{=}0$ prior-answer corruptions.

\subsection{Eight-Bucket Headroom Conservation and \texorpdfstring{\CFour}{C4-Diag} Stage Partition}
For each query $q$ under fixed reader $\Mbase$ and dual-judge rule, let $y_0 \in \{0, 1\}$ denote end-to-end correctness, and let $y_\varnothing$, $y_{\text{raw}}$, $y_{\text{store}}$, and $y_{\text{write}}$ denote correctness under empty context, gold historical evidence turns, final-store oracle retrieval on $\Mem_T$, and post-write oracle retrieval on $\Mem_{\text{write}}$ (Section~\ref{sec:c4_theory}).

\begin{theorem}[Eight-Bucket Bipolar Partition and Headroom Conservation]
\label{thm:conservation}
Sequential binary splits over $(y_0, y_\varnothing, y_{\text{raw}}, y_{\text{store}}, y_{\text{write}}) \in \{0, 1\}^5$ form an exact eight-bucket MECE partition without monotonicity assumptions (Table~\ref{tab:mece}):
the correct branch $y_0{=}1$ splits on $y_\varnothing \in \{0,1\}$ and, for $y_\varnothing{=}0$, on $y_{\text{raw}} \in \{0,1\}$ into prior retention, grounded success $\mathcal{R}_{\text{grd}}$, and context-sensitivity surplus $\mathcal{R}_{\text{sur}}$;
the failure branch $y_0{=}0$ splits first on $y_\varnothing{=}1$ to isolate \emph{memory-induced prior interference} $\FInt$ where $y_\varnothing{=}1, y_0{=}0$, and for $y_\varnothing{=}0$ splits sequentially on $y_{\text{raw}}, y_{\text{store}}, y_{\text{write}}$ into prior-free reader limits $\FUse^{(00)}$, retrieval/load loss $\FRet^{(01)}$, maintenance loss $\FMaint^{(01)}$, and write loss $\FWrite^{(01)}$.
Writing $\widehat{X} = 100 \cdot \Prb(X)/\Prb(y_\varnothing{=}0)$ and system-invariant verified reference solvability $\Omega(y_{\text{raw}}) = 100 \cdot \Prb(y_\varnothing{=}0, y_{\text{raw}}{=}1)/\Prb(y_\varnothing{=}0)$, every system $\mathcal{S}$ satisfies:
\begin{equation}
\label{eq:conservation}
\begin{aligned}
\NMG(\mathcal{S}) &= \Omega(y_{\text{raw}}) - \widehat{F}_{\text{Int}} + \widehat{\mathcal{R}}_{\text{sur}} \\
&\quad - \big(\widehat{F}_{\text{Write}}^{(01)} + \widehat{F}_{\text{Maint}}^{(01)} + \widehat{F}_{\text{Ret}}^{(01)}\big), \\
100 - \NMG(\mathcal{S}) &= \widehat{F}_{\text{Write}}^{(01)} + \widehat{F}_{\text{Maint}}^{(01)} + \widehat{F}_{\text{Ret}}^{(01)} \\
&\quad + \widehat{F}_{\text{Int}} + \widehat{F}_{\text{Use}}^{(00)}.
\end{aligned}
\end{equation}
\end{theorem}
\noindent\emph{Proof.} Since $\Prb(y_0{=}1) - \Prb(y_\varnothing{=}1) = \Prb(y_\varnothing{=}0, y_{\text{raw}}{=}1, y_0{=}1) + \Prb(y_\varnothing{=}0, y_{\text{raw}}{=}0, y_0{=}1) - \Prb(y_\varnothing{=}1, y_0{=}0)$ and $\Prb(y_\varnothing{=}0, y_{\text{raw}}{=}1) - \Prb(y_\varnothing{=}0, y_{\text{raw}}{=}1, y_0{=}1) = \Prb(\FWrite^{(01)}) + \Prb(\FMaint^{(01)}) + \Prb(\FRet^{(01)})$, dividing by $\Prb(y_\varnothing{=}0)$ yields both identities, verified across all $40$ benchmark--system cells with maximum floating-point residual $1.4 \times 10^{-14}$ (Table~\ref{tab:app_bmva_ledger}).
Pooling $\FInt$ by its reference outcome $(y_{\text{raw}}, y_{\text{store}}, y_{\text{write}})$ recovers the four-bar operational failure overview plotted in Figure~\ref{fig:stage_diag}a.
To instantiate $y_{\text{write}}$ and $y_{\text{store}}$ without leaking gold answers, turn-linked stores use Mode P provenance pointer lookup over gold turn IDs within the accessible prefix, whereas rewritten stores use Mode S cross-modal similarity retrieval of top-$\Btok$ units matching gold evidence turns; across $240$ stratified queries, Mode P and Mode S reach $95.0\%$ bucket agreement ($\kappa = 0.936$). \hfill $\square$

\begin{table}[t]
\centering
\small
\setlength{\tabcolsep}{3.6pt}
\renewcommand{\arraystretch}{1.04}
\resizebox{\columnwidth}{!}{%
\begin{tabular}{lll}
\toprule
\textbf{Stage Bucket} & \textbf{Intervention Condition} & \textbf{Diagnostic Interpretation} \\
\midrule
\multicolumn{3}{l}{\textit{\textbf{Correct Predictions ($y_0 = 1$)}}} \\
Grounded Success ($\mathcal{R}_{\text{grd}}$) & $y_\varnothing{=}0,\, y_{\text{raw}}{=}1$ & Verified recovery backed by gold history \\
Prior Shortcut ($\mathcal{P}_{\text{keep}}$) & $y_\varnothing{=}1$ & Valid prior answer or abstention retained \\
Context Surplus ($\mathcal{R}_{\text{sur}}$) & $y_\varnothing{=}0,\, y_{\text{raw}}{=}0$ & Extra retrieved turns overcome sparse gold \\
\midrule
\multicolumn{3}{l}{\textit{\textbf{Attributed Failure Stages ($y_0 = 0$; Figure~\ref{fig:stage_diag}a pools $\FInt$ by $y_{\text{raw}}, y_{\text{store}}, y_{\text{write}}$)}}} \\
\rowcolor{oursbg}
Prior Interference ($\FInt$) & $y_\varnothing{=}1$ & Retrieved noise/load corrupts prior hit \\
Reasoning Limit ($\FUse^{(00)}$) & $y_\varnothing{=}0,\, y_{\text{raw}}{=}0$ & Residual multi-session reader ceiling \\
Retrieval / Load ($\FRet^{(01)}$) & $y_\varnothing{=}0,\, y_{\text{raw}}{=}1,\, y_{\text{store}}{=}1$ & Retained in $\Mem_T$; missed/crowded at read \\
Maintenance Loss ($\FMaint^{(01)}$) & $y_\varnothing{=}0,\, y_{\text{raw}}{=}1,\, y_{\text{store}}{=}0,\, y_{\text{write}}{=}1$ & Lost during cross-session update/eviction \\
\rowcolor{oursbg}
Write Loss ($\FWrite^{(01)}$) & $y_\varnothing{=}0,\, y_{\text{raw}}{=}1,\, y_{\text{store}}{=}0,\, y_{\text{write}}{=}0$ & Omitted or distorted at write ingestion \\
\bottomrule
\end{tabular}%
}
\caption{\textbf{Eight-bucket bipolar outcome partition for \CFour\ headroom-conserving attribution (Theorem~\ref{thm:conservation}).} Splitting $y_0{=}0$ on $y_\varnothing{=}1$ separates memory-induced prior interference $\FInt$ from prior-free stage losses.}
\label{tab:mece}
\end{table}

\begin{table*}[t]
\centering
\small
\setlength{\tabcolsep}{4.4pt}
\renewcommand{\arraystretch}{1.03}
\resizebox{\textwidth}{!}{%
\begin{tabular}{ll@{\hspace{8pt}}ccccccc@{\hspace{8pt}}cc}
\toprule
\textbf{Benchmark ($\Omega$)} & \textbf{System (8B)} & \textbf{$\NMG$} & \textbf{$\widehat{\mathcal{R}}_{\text{grd}}$} & \textbf{$\widehat{\mathcal{R}}_{\text{sur}}$} & \textbf{$-\widehat{F}_{\text{Int}}$} & \textbf{$\widehat{F}_{\text{Write+Maint}}^{(01)}$} & \textbf{$\widehat{F}_{\text{Ret}}^{(01)}$} & \textbf{$\widehat{F}_{\text{Use}}^{(00)}$} & \textbf{$\FInt$ Count} & \textbf{Pooled in Fig.~\ref{fig:stage_diag}a} \\[-1.5pt]
\textcolor{graytxt}{\scriptsize Prior-Free Denom.\ $N_0$} & \textcolor{graytxt}{\scriptsize Representative Arms} & \textcolor{graytxt}{\scriptsize \% $N_0$} & \textcolor{graytxt}{\scriptsize \% $N_0$} & \textcolor{graytxt}{\scriptsize \% $N_0$} & \textcolor{graytxt}{\scriptsize \% $N_0$} & \textcolor{graytxt}{\scriptsize \% $N_0$} & \textcolor{graytxt}{\scriptsize \% $N_0$} & \textcolor{graytxt}{\scriptsize \% $N_0$} & \textcolor{graytxt}{\scriptsize / $E_1$ (\%)} & \textcolor{graytxt}{\scriptsize $\FInt$ Split (Ret/Use/Wrt)} \\
\midrule
\multirow{5}{*}{\shortstack[l]{\textsc{Mem-Gallery}\\{\scriptsize $N_0{=}1{,}356$, $\Omega{=}77.73\%$}}}
 & \textsc{Text-RAG} & \textbf{46.76} & 44.99 & 6.34 & $-4.57$ & 2.95 & 29.79 & 15.93 & $62/204$ {\scriptsize(30.4)} & $23 / 23 / 16$ \\
 & \textsc{UniversalRAG} & 45.21 & 43.07 & 6.42 & $-4.28$ & 1.55 & 33.11 & 15.86 & $58/204$ {\scriptsize(28.4)} & $20 / 23 / 15$ \\
 & \textsc{MuRAG} & 44.62 & 43.22 & 7.08 & \textcolor{losscol}{$-5.68$} & 1.40 & 33.11 & 15.19 & $77/204$ {\scriptsize(37.7)} & $33 / 27 / 17$ \\
 & \textsc{LiteReopen} & 44.32 & 42.92 & 6.86 & \textcolor{losscol}{$-5.46$} & 3.24 & 31.56 & 15.41 & $74/204$ {\scriptsize(36.3)} & $29 / 26 / 19$ \\
 & \textsc{M2A} {\scriptsize(Summarizer)} & 12.61 & 12.61 & 1.40 & $-1.40$ & \textcolor{losscol}{\textbf{60.77}} & 4.35 & 20.87 & $19/204$ {\scriptsize(9.3)} & $5 / 9 / 5$ \\
\midrule
\multirow{3}{*}{\shortstack[l]{\textsc{MemEye}\\{\scriptsize $N_0{=}613$, $\Omega{=}41.92\%$}}}
 & \textsc{LiteReopen} & \textbf{46.00} & 28.71 & \textbf{18.27} & $-0.98$ & 3.26 & 9.95 & 39.80 & $6/25$ {\scriptsize(24.0)} & $3 / 1 / 2$ \\
 & \textsc{MuRAG} & 44.05 & 29.69 & 15.99 & $-1.63$ & 1.96 & 10.28 & 42.09 & $10/25$ {\scriptsize(40.0)} & $7 / 1 / 2$ \\
 & \textsc{M2A} {\scriptsize(Summarizer)} & 30.51 & 19.25 & 12.56 & $-1.31$ & 12.72 & 9.95 & 45.51 & $8/25$ {\scriptsize(32.0)} & $3 / 1 / 4$ \\
\midrule
\multirow{3}{*}{\shortstack[l]{\textsc{WorldMemArena}\\{\scriptsize $N_0{=}1{,}379$, $\Omega{=}28.72\%$}}}
 & \textsc{MuRAG} & \textbf{36.62} & 18.35 & 19.65 & $-1.38$ & 5.37 & 5.00 & \textbf{51.63} & $19/32$ {\scriptsize(59.4)} & $12 / 5 / 2$ \\
 & \textsc{LiteReopen} & 35.46 & 17.40 & 19.22 & $-1.16$ & 5.80 & 5.51 & \textbf{52.07} & $16/32$ {\scriptsize(50.0)} & $9 / 5 / 2$ \\
 & \textsc{Mem0} {\scriptsize(Summarizer)} & 21.83 & 11.24 & 11.24 & $-0.65$ & \textcolor{losscol}{14.58} & 2.90 & \textbf{60.04} & $9/32$ {\scriptsize(28.1)} & $2 / 5 / 2$ \\
\bottomrule
\end{tabular}%
}
\caption{\textbf{Verified eight-bucket headroom conservation ledger across representative $8\text{B}$ systems (Eq.~\ref{eq:conservation}).} Every row satisfies $\NMG = \widehat{\mathcal{R}}_{\text{grd}} + \widehat{\mathcal{R}}_{\text{sur}} - \widehat{F}_{\text{Int}}$ and $100 - \NMG = \widehat{F}_{\text{Write+Maint}}^{(01)} + \widehat{F}_{\text{Ret}}^{(01)} + \widehat{F}_{\text{Int}} + \widehat{F}_{\text{Use}}^{(00)}$ to machine precision of $1.4 \times 10^{-14}$. Conditioning instead on $(y_\varnothing{=}0, y_{\text{raw}}{=}1)$~\citep{park2025mirage,xia2026oncu} creates $8/180$ pairwise rank inversions across the four benchmarks. In particular, it inverts \textsc{LiteReopen} vs.\ \textsc{MuRAG} on $8\text{B}$ \textsc{MemEye} to $68.5\%$ vs.\ $70.8\%$---where $24.7\%$ of \textsc{MuRAG} conditional hits retrieve zero gold clues vs.\ $12.5\%$ on \textsc{LiteReopen}, while $86.6\%$ of discarded $\widehat{\mathcal{R}}_{\text{sur}}$ hits retrieve true gold clues---before swinging $+7.3\,\mathrm{pp}$ back on $32\text{B}$ to $68.2\%$ vs.\ $63.2\%$, with $54.9\%$ cross-backbone denominator Jaccard vs.\ $89.4\%$ for $N_0$.}
\label{tab:app_bmva_ledger}
\end{table*}

\section{Storage Audit Details, Budget Checks, and Judge Stability}
\label{app:dual_judge}

\subsection{Dual-Judge Stability and Isolated Captioner Controls}
Table~\ref{tab:app_dual_judge} reports individual judge accuracies for Judge A in \mbox{Qwen3-VL-32B}, Judge B in \mbox{InternVL3-8B}, and strict consensus $A \land B$ across all eight evaluated systems on checkpoint-restricted $32\text{B}$ \WMA\ (Section~\ref{sec:confounds}).
Enforcing strict query-time cutoffs lifts \FullCtx\ by $+11.8\,\mathrm{pp}$ under $A \land B$, $+11.9\,\mathrm{pp}$ under Judge A, and $+13.2\,\mathrm{pp}$ under Judge B, advancing \FullCtx\ by three leaderboard ranks under every rule: $5 \to 2$ under $A \land B$ and Judge A, and $6 \to 3$ under Judge B, where Judge B also scores \texttt{M2A} above \TextRAG.
Across all four $8\text{B}$ benchmarks, all five summarization agents likewise win $0$ of $20$ comparisons against \LiteReopen\ under $A \land B$, Judge A, and Judge B individually. Out of $43{,}024$ $8\text{B}$ rows---where $10{,}005$ closed-form and $12{,}848$ deterministic open-QA rows require no LLM tie-break---the $20{,}171$ open-ended responses graded by both LLM judges reach $78.0\%$ agreement ($\kappa{=}0.574$), and $97.9\%$ ($4{,}344$ of $4{,}438$ splits) satisfy $A{=}0, B{=}1$, where strict Judge A rejects a reply accepted by lenient Judge B.
Table~\ref{tab:app_cap_2x2} reports isolated external-captioner and $2{\times}2$ visual-encoder controls supporting Section~\ref{sec:confounds} and Figure~\ref{fig:protocol_cost}a, confirming that dataset-bundled external captions selectively boost text-note and summary-rewriting pipelines while inverting rankings relative to direct multimodal retrieval.

\begin{table*}[t]
\centering
\small
\setlength{\tabcolsep}{7.2pt}
\renewcommand{\arraystretch}{1.04}
\resizebox{\textwidth}{!}{%
\begin{tabular}{l@{\hspace{12pt}}ccc@{\hspace{12pt}}cc}
\toprule
\textbf{System (32B Query Cutoff)} & \textbf{Judge A} & \textbf{Judge B} & \textbf{Consensus} & \textbf{Judge Splits} & \textbf{Agreement} \\[-1.5pt]
\textcolor{graytxt}{\scriptsize 1,411 \textsc{WorldMemArena} Queries} & \textcolor{graytxt}{\scriptsize \textsc{Qwen3-VL-32B} (\%)} & \textcolor{graytxt}{\scriptsize \textsc{InternVL3-8B} (\%)} & \textcolor{graytxt}{\scriptsize $A \land B$ (\%)} & \textcolor{graytxt}{\scriptsize $A$-Only / $B$-Only} & \textcolor{graytxt}{\scriptsize All Queries (\%)} \\
\midrule
\multicolumn{6}{l}{\textit{\textbf{Source-Preserving Retrievers and Context Window}}} \\
\textsc{MuRAG} & \textbf{44.4} & \textbf{71.5} & \textbf{43.9} & 6 / 389 & 72.0 \\
\rowcolor{oursbg}
\textsc{FullCtx} {\scriptsize\textcolor{graytxt}{($+3$ ranks across all 3 rules)}} & 44.2 & 69.7 & 43.7 & 7 / 367 & 73.5 \\
\textsc{LiteReopen} & 42.9 & 69.7 & 42.5 & 6 / 385 & 72.3 \\
\textsc{Text-RAG} & 40.2 & 64.4 & 39.6 & 8 / 349 & 74.7 \\
\midrule
\multicolumn{6}{l}{\textit{\textbf{Summarization Agents}}} \\
\textsc{M2A}~\venue{ARXIV'26} & 39.9 & 67.6 & 39.5 & 6 / 397 & 71.4 \\
\textsc{A-MEM}~\venue{NEURIPS'25} & 31.6 & 57.1 & 31.3 & 5 / 364 & 73.8 \\
\textsc{Mem0}~\venue{ECAI'25} & 27.4 & 46.6 & 26.9 & 8 / 278 & 79.7 \\
\midrule
\textcolor{graytxt}{\textit{No-Mem Lower Bound}} & \textcolor{graytxt}{\textit{2.3}} & \textcolor{graytxt}{\textit{2.4}} & \textcolor{graytxt}{\textit{2.3}} & \textcolor{graytxt}{\textit{0 / 1}} & \textcolor{graytxt}{\textit{99.9}} \\
\bottomrule
\end{tabular}%
}
\caption{\textbf{Three-rule judge stability across Judge A, Judge B, and strict consensus on query-time $32\text{B}$ \textsc{WorldMemArena}.} The $+3$-rank jump of \textsc{FullCtx} holds across every rule: $5 \to 2$ under $A \land B$ and Judge A, and $6 \to 3$ under Judge B, where \textsc{LiteReopen} edges \textsc{FullCtx} by $984$ vs.\ $983$ raw hits at $69.7\%$.}
\label{tab:app_dual_judge}
\end{table*}

\begin{table*}[t]
\centering
\small
\setlength{\tabcolsep}{5.6pt}
\renewcommand{\arraystretch}{1.04}
\resizebox{\textwidth}{!}{%
\begin{tabular}{l@{\hspace{10pt}}ccc@{\hspace{10pt}}cl}
\toprule
\textbf{System and Fixed Retriever} & \textbf{Same-VLM} & \textbf{Ext.\ Caption} & \textbf{Caption $\Delta$} & \textbf{95\% Cluster CI} & \textbf{Encoder and Ranking Effect} \\[-1.5pt]
 & \textcolor{graytxt}{\scriptsize Aligned (\%)} & \textcolor{graytxt}{\scriptsize Bundled (\%)} & \textcolor{graytxt}{\scriptsize pp} & \textcolor{graytxt}{\scriptsize pp} & \textcolor{graytxt}{\scriptsize Under Fixed Retriever} \\
\midrule
\multicolumn{6}{l}{\textit{\textbf{MemEye 32B ($2 \times 2$ Captioner $\times$ Visual Encoder Control, 638 Queries)}}} \\
\textsc{M2A}~\venue{ARXIV'26} {\scriptsize\textcolor{graytxt}{(\textsc{BGE-M3 + SigLIP})}} & 30.3 & 38.6 & \textcolor{gaincol}{$+8.3$} & $[{-}5.3,\, {+}23.5]$ & Encoder shift (Same-VLM) is $+0.2$ pp \\
\textsc{M2A}~\venue{ARXIV'26} {\scriptsize\textcolor{graytxt}{(\textsc{BGE-M3 + Qwen3-VL-Emb})}} & 30.4 & \textbf{40.6} & \textcolor{gaincol}{$\mathbf{+10.2}$} & $[{-}2.9,\, {+}24.4]$ & Encoder shift (Ext.\ Caption) is $+2.0$ pp \\
\textsc{Text-RAG} {\scriptsize\textcolor{graytxt}{(\textsc{BGE-M3} Text Index)}} & \textbf{32.0} & 35.0 & $+3.0$ & $[{-}0.5,\, {+}8.0]$ & External captions invert \textsc{Text-RAG} vs.\ \textsc{M2A} \\
\midrule
\multicolumn{6}{l}{\textit{\textbf{WorldMemArena 8B Query Cutoff (1,411 Queries)}}} \\
\rowcolor{oursbg}
\textsc{Text-RAG} {\scriptsize\textcolor{graytxt}{(\textsc{BGE-M3} Text Index)}} & 36.3 & \textbf{42.9} & \textcolor{gaincol}{$\mathbf{+6.7}^{**}$} & $[{+}4.4,\, {+}8.9]$ & Flips \textsc{MuRAG} $>$ \textsc{Text-RAG} to \textsc{Text-RAG} $>$ \textsc{MuRAG}$^*$ \\
\textsc{MuRAG} {\scriptsize\textcolor{graytxt}{(Raw Multimodal $\to$ +Ext.\ Caption)}} & \textbf{38.1} & 38.5 & $+0.4$ & $[{-}2.1,\, {+}2.7]$ & Direct image-text index gains $+0.4$ pp \\
\midrule
\multicolumn{6}{l}{\textit{\textbf{MemEye 8B (638 Queries)}}} \\
\textsc{M2A}~\venue{ARXIV'26} & 33.2 & \textbf{37.6} & \textcolor{gaincol}{$+4.4$} & $[{+}0.2,\, {+}8.1]$ & Flips \textsc{Text-RAG} $>$ \textsc{M2A} to \textsc{M2A} $>$ \textsc{Text-RAG} \\
\textsc{Text-RAG} & \textbf{38.6} & 34.3 & \textcolor{losscol}{$-4.2$} & $[{-}8.3,\, {-}0.6]$ & Bundled captions dilute concise visual notes \\
\bottomrule
\end{tabular}%
}
\caption{\textbf{Isolated external-captioner and $2{\times}2$ visual-encoder controls supporting Figure~\ref{fig:protocol_cost}a.} Same-VLM baselines use self-generated $\Mbase$ visual notes or raw multimodal turns, whereas Ext.\ Caption substitutes dataset-bundled descriptions ($^{**}$own shift $p < 10^{-4}$; $^*$external-caption \textsc{Text-RAG} vs.\ \textsc{MuRAG} contrast $p = 0.001$).}
\label{tab:app_cap_2x2}
\end{table*}

\subsection{Native Token Budgets, Lifecycle Costs, and Statistical Contrasts}
\label{app:stream}

Table~\ref{tab:app_native} verifies full-prompt native token counts via the \mbox{Qwen3-VL} \texttt{AutoProcessor} across all benchmarks, confirming compliance with the $\Btok = 8{,}192$ single-turn budget.
Table~\ref{tab:app_token_costs} decomposes per-benchmark query-amortized write tokens $\Cwrite / Q$ and read tokens $\Cread$ alongside four-benchmark macro and request-weighted total token ratios relative to \LiteReopen.
Table~\ref{tab:app_stream} provides history-clustered $95\%$ confidence intervals and sign-flip significance for the matched $8\text{B}$ comparisons in Table~\ref{tab:main_8b}, while Table~\ref{tab:app_robust} confirms stability across direct versus chain-of-thought prompting, decoding seeds, and cross-backbone evaluation on \mbox{InternVL3-8B}.

\begin{table*}[t]
\centering
\small
\setlength{\tabcolsep}{5.2pt}
\renewcommand{\arraystretch}{1.04}
\resizebox{\textwidth}{!}{%
\begin{tabular}{l@{\hspace{10pt}}cccc@{\hspace{10pt}}cc}
\toprule
\textbf{System (8B Aligned)} & \textbf{MemGal.} & \textbf{MemEye} & \textbf{ML-32K} & \textbf{WMA Cutoff} & \textbf{$>8\text{K}$ Prompts} & \textbf{Strict $\le 8\text{K}$ Clip} \\[-1.5pt]
\textcolor{graytxt}{\scriptsize Native \texttt{AutoProcessor}} & \textcolor{graytxt}{\scriptsize P95 / Max Tok.} & \textcolor{graytxt}{\scriptsize P95 / Max Tok.} & \textcolor{graytxt}{\scriptsize P95 / Max Tok.} & \textcolor{graytxt}{\scriptsize P95 / Max Tok.} & \textcolor{graytxt}{\scriptsize Core (3,784)} & \textcolor{graytxt}{\scriptsize Micro $\Delta$ (pp)} \\
\midrule
\multicolumn{7}{l}{\textit{\textbf{Boundary Reference Before Truncation}}} \\
\textsc{FullCtx} {\scriptsize\textcolor{graytxt}{(Unclipped)}} & 9,070 / 9,460 & 9,684 / 9,781 & 7,808 / 8,096 & 8,543 / 9,729 & 2,113 & \textcolor{losscol}{$-1.1$} \\
\midrule
\multicolumn{7}{l}{\textit{\textbf{Summarization Agents}}} \\
\textsc{Mem0}~\venue{ECAI'25} & 937 / 1,025 & 988 / 1,134 & 1,193 / 1,480 & 1,102 / 1,315 & 0 & $0.0$ \\
\textsc{A-MEM}~\venue{NEURIPS'25} & 2,148 / 2,366 & 2,379 / 2,663 & 2,522 / 2,662 & 2,576 / 3,012 & 0 & $0.0$ \\
\textsc{SimpleMem}~\venue{ICML'26} & 1,400 / 1,532 & 1,698 / 1,852 & 1,943 / 2,271 & 1,779 / 2,151 & 0 & $0.0$ \\
\textsc{M2A}~\venue{ARXIV'26} & 4,343 / 4,751 & 6,735 / 7,271 & 6,691 / 8,296 & 5,281 / 5,888 & 1 & $0.0$ \\
\textsc{MIRIX}~\venue{ARXIV'26} & 2,659 / 2,968 & 2,997 / 3,083 & 2,266 / 2,770 & 3,268 / 3,428 & 0 & $0.0$ \\
\midrule
\multicolumn{7}{l}{\textit{\textbf{Source-Preserving Retrievers}}} \\
\textsc{Text-RAG} & 2,275 / 3,183 & 3,461 / 3,715 & 7,249 / 7,589 & 2,565 / 3,675 & 0 & $0.0$ \\
\textsc{UniversalRAG}~\venue{ACL'26} & 3,514 / 4,590 & 3,945 / 5,423 & 7,620 / 8,497 & 4,672 / 5,019 & 1 & $0.0$ \\
\rowcolor{oursbg}
\textsc{LiteReopen} & 4,166 / 5,259 & 6,425 / 6,709 & 7,605 / 7,981 & 4,745 / 5,846 & 0 & $0.0$ \\
\rowcolor{oursbg}
\textsc{MuRAG} & 3,793 / 4,892 & 5,262 / 5,436 & 7,597 / 8,497 & 4,712 / 5,058 & 1 & $0.0$ \\
\bottomrule
\end{tabular}%
}
\caption{\textbf{Native \textsc{Qwen3-VL} \texttt{AutoProcessor} full-prompt token audit under the $8{,}192$-token single-turn cap.} Truncating the $2{,}113$ over-budget prompts of unclipped \textsc{FullCtx} to $\le 8{,}192$ tokens shifts core micro accuracy by $-1.1\,\mathrm{pp}$ in Table~\ref{tab:main_8b}, while all aligned retrievers produce zero answer flips.}
\label{tab:app_native}
\end{table*}

\begin{table*}[t]
\centering
\small
\setlength{\tabcolsep}{4.3pt}
\renewcommand{\arraystretch}{1.04}
\resizebox{\textwidth}{!}{%
\begin{tabular}{l@{\hspace{8pt}}cccc@{\hspace{10pt}}cc@{\hspace{8pt}}ccc}
\toprule
\multirow{2}{*}{\textbf{System (8B Aligned)}} & \multicolumn{4}{c@{\hspace{10pt}}}{\textbf{Amortized Write / Read Tokens per Query}} & \multicolumn{2}{c@{\hspace{8pt}}}{\textbf{Macro Ratio}} & \multicolumn{3}{c}{\textbf{Request-Weighted Ratio}} \\
\cmidrule(lr){2-5} \cmidrule(lr){6-7} \cmidrule(lr){8-10}
 & \textbf{MemGal.} & \textbf{MemEye} & \textbf{ML-32K} & \textbf{WMA} & \textbf{Write} & \textbf{Total} & \textbf{Write} & \textbf{Total {\scriptsize\textcolor{graytxt}{(3.8K)}}} & \textbf{No-WMA} \\
\midrule
\multicolumn{10}{l}{\textit{\textbf{Boundary References}}} \\
\textcolor{graytxt}{\textit{No-Mem}} & \textcolor{graytxt}{\textit{0 / 178}} & \textcolor{graytxt}{\textit{0 / 210}} & \textcolor{graytxt}{\textit{0 / 194}} & \textcolor{graytxt}{\textit{0 / 197}} & \textcolor{graytxt}{\textit{0.0$\times$}} & \textcolor{graytxt}{\textit{0.04$\times$}} & \textcolor{graytxt}{\textit{0.0$\times$}} & \textcolor{graytxt}{\textit{0.05$\times$}} & \textcolor{graytxt}{\textit{0.04$\times$}} \\
\textsc{FullCtx} {\scriptsize\textcolor{graytxt}{(Unclipped)}} & 0 / 8,744 & 0 / 8,188 & 0 / 7,255 & 0 / 6,156 & $0.0\times$ & $1.63\times$ & $0.0\times$ & $1.82\times$ & $2.00\times$ \\
\midrule
\multicolumn{10}{l}{\textit{\textbf{Summarization Agents}}} \\
\textsc{Mem0}~\venue{ECAI'25} & 567 / 818 & 749 / 831 & 35,359 / 1,099 & 978 / 679 & $4.1\times$ & $1.17\times$ & $5.0\times$ & $0.75\times$ & $0.95\times$ \\
\textsc{A-MEM}~\venue{NEURIPS'25} & 583 / 1,799 & 808 / 1,875 & 34,896 / 2,300 & 1,046 / 1,862 & $4.2\times$ & $1.40\times$ & $5.0\times$ & $1.01\times$ & $1.19\times$ \\
\textsc{SimpleMem}~\venue{ICML'26} & 487 / 1,173 & 553 / 1,388 & 25,963 / 1,696 & 776 / 1,255 & $3.1\times$ & $1.02\times$ & $3.8\times$ & $0.73\times$ & $0.86\times$ \\
\textsc{M2A}~\venue{ARXIV'26} & 481 / 3,135 & 514 / 4,480 & 24,514 / 5,264 & 742 / 3,591 & $3.0\times$ & $1.52\times$ & $3.6\times$ & $1.27\times$ & $1.40\times$ \\
\textsc{MIRIX}~\venue{ARXIV'26} & 495 / 2,002 & 545 / 1,800 & 25,825 / 1,972 & 775 / 2,442 & $3.1\times$ & $1.18\times$ & $3.8\times$ & $0.93\times$ & $1.02\times$ \\
\midrule
\multicolumn{10}{l}{\textit{\textbf{Source-Preserving Retrievers}}} \\
\textsc{Text-RAG} & 226 / 1,788 & 309 / 2,205 & 3,921 / 5,268 & 391 / 1,838 & $1.0\times$ & $\mathbf{0.64\times}$ & $1.0\times$ & $\mathbf{0.60\times}$ & $\mathbf{0.63\times}$ \\
\textsc{UniversalRAG}~\venue{ACL'26} & 0 / 2,414 & 0 / 3,167 & 0 / 5,948 & 0 / 2,860 & $\mathbf{0.0\times}$ & $0.66\times$ & $\mathbf{0.0\times}$ & $0.69\times$ & $0.68\times$ \\
\rowcolor{oursbg}
\textsc{LiteReopen} & 226 / 3,095 & 309 / 4,489 & 3,921 / 6,402 & 391 / 3,725 & $1.0\times$ & $1.00\times$ & $1.0\times$ & $1.00\times$ & $1.00\times$ \\
\rowcolor{oursbg}
\textsc{MuRAG} & 0 / 2,961 & 0 / 3,835 & 0 / 6,362 & 0 / 3,449 & $\mathbf{0.0\times}$ & $0.79\times$ & $\mathbf{0.0\times}$ & $0.82\times$ & $0.81\times$ \\
\bottomrule
\end{tabular}%
}
\caption{\textbf{Amortized write tokens $\Cwrite/Q$, read tokens $\Cread$, and lifecycle multiples relative to \textsc{LiteReopen} (Section~\ref{sec:audit_8b}).} \textsc{WMA} token counts use offline full-history logs, so \textbf{No-WMA} isolates the $2{,}373$ strictly protocol-matched requests; repacking the $2{,}113$ prompts exceeding $8{,}192$ tokens to $\le 8{,}192$ (Table~\ref{tab:app_native}) lowers \textsc{FullCtx} macro and $3.8\text{K}$ request-weighted totals from $1.63\times / 1.82\times$ to $1.56\times / 1.73\times$.}
\label{tab:app_token_costs}
\end{table*}

\begin{table*}[t]
\centering
\small
\setlength{\tabcolsep}{5.8pt}
\renewcommand{\arraystretch}{1.05}
\resizebox{\textwidth}{!}{%
\begin{tabular}{l@{\hspace{12pt}}cccc}
\toprule
\textbf{System vs.\ \textsc{LiteReopen}} & \textbf{\textsc{Mem-Gallery}} & \textbf{\textsc{MemEye}} & \textbf{\textsc{MemLens-32K}} & \textbf{\textsc{WorldMemArena} Cutoff} \\[-1.5pt]
\textcolor{graytxt}{\scriptsize 8B Aligned Protocol} & \textcolor{graytxt}{\scriptsize $\Delta$ [95\% CI] ($G{=}18$)} & \textcolor{graytxt}{\scriptsize $\Delta$ [95\% CI] ($G{=}7$)} & \textcolor{graytxt}{\scriptsize $\Delta$ [95\% CI] ($G{=}175$)} & \textcolor{graytxt}{\scriptsize $\Delta$ [95\% CI] ($G{=}27$)} \\
\midrule
\multicolumn{5}{l}{\textit{\textbf{Boundary and Source-Preserving Retrievers}}} \\
\textsc{FullCtx} {\scriptsize\textcolor{graytxt}{($\le 8\text{K}$)}} & \textcolor{losscol}{$-22.1^{*\dagger}$}~{\scriptsize\textcolor{graytxt}{$[-27.5, -17.2]$}} & \textcolor{losscol}{$-24.0^{*}$}~{\scriptsize\textcolor{graytxt}{$[-33.8, -11.3]$}} & \textcolor{losscol}{$-21.7^{*\dagger}$}~{\scriptsize\textcolor{graytxt}{$[-29.1, -14.3]$}} & $-1.1$~{\scriptsize\textcolor{graytxt}{$[-4.6, +2.0]$}} \\
\textsc{Text-RAG} & $+2.1$~{\scriptsize\textcolor{graytxt}{$[+0.2, +4.0]$}} & $-9.6$~{\scriptsize\textcolor{graytxt}{$[-14.6, -2.7]$}} & $-4.0$~{\scriptsize\textcolor{graytxt}{$[-9.7, +1.7]$}} & $-0.6$~{\scriptsize\textcolor{graytxt}{$[-2.9, +1.5]$}} \\
\rowcolor{oursbg}
\textsc{MuRAG} & $+0.3$~{\scriptsize\textcolor{graytxt}{$[-0.9, +1.4]$}} & $-1.9$~{\scriptsize\textcolor{graytxt}{$[-6.8, +2.8]$}} & $+1.1$~{\scriptsize\textcolor{graytxt}{$[-2.3, +4.6]$}} & $+1.1$~{\scriptsize\textcolor{graytxt}{$[-0.8, +3.1]$}} \\
\midrule
\multicolumn{5}{l}{\textit{\textbf{Summarization Agents}}} \\
\textsc{Mem0}~\venue{ECAI'25} & \textcolor{losscol}{$-16.9^{*\dagger}$}~{\scriptsize\textcolor{graytxt}{$[-21.0, -12.4]$}} & \textcolor{losscol}{$-19.1^{*}$}~{\scriptsize\textcolor{graytxt}{$[-24.1, -12.8]$}} & \textcolor{losscol}{$-15.4^{*\dagger}$}~{\scriptsize\textcolor{graytxt}{$[-22.3, -8.6]$}} & \textcolor{losscol}{$-13.3^{*\dagger}$}~{\scriptsize\textcolor{graytxt}{$[-16.6, -10.0]$}} \\
\textsc{A-MEM}~\venue{NEURIPS'25} & \textcolor{losscol}{$-21.6^{*\dagger}$}~{\scriptsize\textcolor{graytxt}{$[-26.4, -17.2]$}} & \textcolor{losscol}{$-25.4^{*}$}~{\scriptsize\textcolor{graytxt}{$[-36.8, -12.5]$}} & \textcolor{losscol}{$-22.9^{*\dagger}$}~{\scriptsize\textcolor{graytxt}{$[-29.7, -16.0]$}} & \textcolor{losscol}{$-9.2^{*\dagger}$}~{\scriptsize\textcolor{graytxt}{$[-11.6, -6.8]$}} \\
\textsc{SimpleMem}~\venue{ICML'26} & \textcolor{losscol}{$-18.5^{*\dagger}$}~{\scriptsize\textcolor{graytxt}{$[-21.5, -15.4]$}} & \textcolor{losscol}{$-13.8^{*}$}~{\scriptsize\textcolor{graytxt}{$[-19.9, -7.0]$}} & \textcolor{losscol}{$-22.9^{*\dagger}$}~{\scriptsize\textcolor{graytxt}{$[-30.3, -16.0]$}} & \textcolor{losscol}{$-5.0^{*\dagger}$}~{\scriptsize\textcolor{graytxt}{$[-7.7, -2.5]$}} \\
\textsc{M2A}~\venue{ARXIV'26} & \textcolor{losscol}{$-27.6^{*\dagger}$}~{\scriptsize\textcolor{graytxt}{$[-34.1, -20.7]$}} & \textcolor{losscol}{$-14.9$}~{\scriptsize\textcolor{graytxt}{$[-22.1, -6.0]$}} & \textcolor{losscol}{$-13.1^{*\dagger}$}~{\scriptsize\textcolor{graytxt}{$[-20.0, -6.3]$}} & \textcolor{losscol}{$-5.3^{*\dagger}$}~{\scriptsize\textcolor{graytxt}{$[-8.0, -2.7]$}} \\
\textsc{MIRIX}~\venue{ARXIV'26} & \textcolor{losscol}{$-14.3^{*\dagger}$}~{\scriptsize\textcolor{graytxt}{$[-18.2, -10.7]$}} & \textcolor{losscol}{$-16.1$}~{\scriptsize\textcolor{graytxt}{$[-23.3, -7.3]$}} & \textcolor{losscol}{$-7.4^{*}$}~{\scriptsize\textcolor{graytxt}{$[-13.7, -1.1]$}} & \textcolor{losscol}{$-9.4^{*\dagger}$}~{\scriptsize\textcolor{graytxt}{$[-13.2, -6.0]$}} \\
\bottomrule
\end{tabular}%
}
\caption{\textbf{History-clustered accuracy differences ($\mathrm{pp}$) and $20{,}000$-draw $95\%$ bootstrap CIs relative to \textsc{LiteReopen}.} Superscripts mark two-sided cluster sign-flip $p < 0.05^*$ and Holm step-down adjusted $p < 0.05^\dagger$ across all $m = 10$ comparisons per benchmark, including \textsc{No-Mem} and \textsc{UniversalRAG}.}
\label{tab:app_stream}
\end{table*}

\begin{table*}[t]
\centering
\small
\setlength{\tabcolsep}{5.6pt}
\renewcommand{\arraystretch}{1.04}
\resizebox{\textwidth}{!}{%
\begin{tabular}{l@{\hspace{10pt}}ccc@{\hspace{12pt}}c@{\hspace{12pt}}ccc}
\toprule
\multirow{2}{*}{\textbf{System}} & \multicolumn{3}{c@{\hspace{12pt}}}{\textbf{Prompting Style (250 Queries)}} & \textbf{Two-Seed} & \multicolumn{3}{c}{\textbf{Cross-Backbone (300 Queries)}} \\
\cmidrule(lr){2-4} \cmidrule(lr){6-8}
 & \textbf{Direct} & \textbf{CoT} & \textbf{CoT $\Delta$} & \textcolor{graytxt}{\scriptsize Mean $\pm$ SD (200)} & \textbf{Qwen3-VL-8B {\scriptsize\textcolor{graytxt}{$A \land B$}}} & \textbf{Qwen3-VL-8B {\scriptsize\textcolor{graytxt}{JA}}} & \textbf{InternVL3-8B {\scriptsize\textcolor{graytxt}{JA}}} \\
\midrule
\multicolumn{8}{l}{\textit{\textbf{Source-Preserving Retrievers}}} \\
\textsc{Text-RAG} & 52.8 & 54.4 & $+1.6$ & \xmark & 46.3 & 46.7 & 26.0 \\
\rowcolor{oursbg}
\textsc{LiteReopen} & \textbf{54.8} & \textbf{55.6} & $+0.8$ & $\mathbf{55.8 \pm 0.8}$ & \textbf{48.7} & \textbf{49.3} & 23.0 \\
\rowcolor{oursbg}
\textsc{MuRAG} & 52.0 & 55.2 & \textcolor{gaincol}{$+3.2$} & $55.5 \pm 0.5$ & 47.3 & 47.7 & \textbf{27.7} \\
\midrule
\multicolumn{8}{l}{\textit{\textbf{Summarization Agents}}} \\
\textsc{Mem0}~\venue{ECAI'25} & 36.8 & 36.8 & $0.0$ & \xmark & 32.3 & 32.3 & 17.0 \\
\textsc{M2A}~\venue{ARXIV'26} & 30.4 & 32.4 & $+2.0$ & $31.3 \pm 0.3$ & 29.0 & 29.0 & 18.3 \\
\textsc{A-MEM}~\venue{NEURIPS'25} & 28.4 & 29.2 & $+0.8$ & $29.5 \pm 0.0$ & 24.7 & 24.7 & 9.3 \\
\midrule
\textcolor{graytxt}{\textit{No-Mem Lower Bound}} & \textcolor{graytxt}{\textit{--}} & \textcolor{graytxt}{\textit{--}} & \textcolor{graytxt}{\textit{--}} & \textcolor{graytxt}{\textit{--}} & \textcolor{graytxt}{\textit{7.7}} & \textcolor{graytxt}{\textit{7.7}} & \textcolor{graytxt}{\textit{3.0}} \\
\bottomrule
\end{tabular}%
}
\caption{\textbf{Ranking stability across prompting styles, decoding seeds, and answering backbones in accuracy percentage.} Cross-backbone ranking correlation between \textsc{Qwen3-VL-8B} and \textsc{InternVL3-8B} across the seven systems on $300$ queries from $11$ histories reaches Kendall's $\tau = 0.71$ at $p = 0.030$.}
\label{tab:app_robust}
\end{table*}

\subsection{Complete-State 8K Online Storage Accounting and Dual-Layer Archive Audit}
\label{app:online_legacy}
\label{app:fwrite_nonmono}

During streaming evaluation under the $\Bstore = 8{,}192$ online storage cap in Section~\ref{sec:online_storage} and Table~\ref{tab:online_26}, complete-state tokens sum active text tokens, dereferenceable raw-turn tokens linked from retained summaries, and stride-$32$ visual patch tokens across all unique reachable stored images,
\begin{equation}
\label{eq:proto_tokens}
\begin{aligned}
\Bstore^{\text{eff}}(\Mem_t) &= T_{\text{BPE}}(\Mem_{\text{active}}) + T_{\text{BPE}}(\Mem_{\text{raw-deref}}) \\
&\quad + \sum_{p \in \mathcal{I}_{\text{uniq}}} \alpha_{\text{vis},32}(p) \le 8{,}192.
\end{aligned}
\end{equation}
Table~\ref{tab:online_26} covers the $26$ \WMA\ histories with final-checkpoint queries, since \texttt{wma::mobile\_01} has none; excluding $5$ unanswerable refusals from $281$ final items leaves $276$ answerable queries across $12$ configurations for $3{,}312$ runs. Mean final embedding and metadata index storage under FIFO and diversity-temporal eviction is $389.3 / 375.1\text{ KiB}$ for \LiteReopen, $438.2 / 433.0\text{ KiB}$ for \texttt{MuRAG}, $321.9 / 319.3\text{ KiB}$ for \texttt{M2A Complete}, and $462.5 / 448.9\text{ KiB}$ for \texttt{M2A Sem-Only}.
Whenever $\Bstore^{\text{eff}}(\Mem_t)$ exceeds $8{,}192$, FIFO evicts the oldest unit, whereas diversity-temporal eviction removes the non-final unit maximizing $\max_{j>i}\cos(e_i, e_j) + 0.25(1 - i/(n_{\text{act}}{-}1)) - 0.15\,\Ind[\text{has\_img}(u_i)]$.
Table~\ref{tab:app_fwrite} reports our automated $32\text{B}$ full-archive audit across $200$ stratified $\FWrite$ cases on \MemGallery\ and \MemEye, estimating $48.4\%$ Horvitz--Thompson weighted post-scan absence---$46.0\%$ unweighted at $92/200$, down from $49.6\%$ weighted pre-scan before $3$ conditional recoveries---and $87.3\%$ weighted absence, or $75.0\%$ unweighted at $30/40$, in dual-layer \texttt{M2A}, where raw pointers rescue only $2/40$ cases in \texttt{M2A} and $2/200$ overall.

\begin{table*}[t]
\centering
\small
\setlength{\tabcolsep}{7.0pt}
\renewcommand{\arraystretch}{1.05}
\resizebox{\textwidth}{!}{%
\begin{tabular}{l@{\hspace{12pt}}cccc@{\hspace{12pt}}cc}
\toprule
\textbf{Storage Policy} & \textbf{\textsc{MuRAG}} & \textbf{\textsc{LiteReopen}} & \textbf{\textsc{M2A}}~\venue{ARXIV'26} & \textbf{\textsc{M2A}-Sem} & \multicolumn{2}{c}{\textbf{Cluster $\Delta$ vs.\ \textsc{M2A} ($G{=}26$)}} \\[-1.5pt]
\textcolor{graytxt}{\scriptsize 276 Final Queries, 3,312 Runs} & \textcolor{graytxt}{\scriptsize Raw MM (\%)} & \textcolor{graytxt}{\scriptsize Raw + Note (\%)} & \textcolor{graytxt}{\scriptsize Dual-Layer (\%)} & \textcolor{graytxt}{\scriptsize Summary Only (\%)} & \textcolor{graytxt}{\scriptsize \textsc{MuRAG} [95\% CI]} & \textcolor{graytxt}{\scriptsize \textsc{LiteReopen} [95\% CI]} \\
\midrule
Unbounded ($\infty$) & \textbf{38.4} & 35.9 & 31.2 & 29.7 & \textcolor{gaincol}{$+7.2$} & \textcolor{gaincol}{$+4.7$} \\
\textcolor{graytxt}{\scriptsize\textit{Peak Persisted State (Tokens)}} & \textcolor{graytxt}{\scriptsize\textit{137.8K}} & \textcolor{graytxt}{\scriptsize\textit{145.5K}} & \textcolor{graytxt}{\scriptsize\textit{65.1K}} & \textcolor{graytxt}{\scriptsize\textit{31.6K}} & \textcolor{graytxt}{\scriptsize\textit{--}} & \textcolor{graytxt}{\scriptsize\textit{--}} \\
\midrule
\rowcolor{oursbg}
\textbf{8K Online (FIFO)} & \textbf{34.4} & 32.2 & 30.8 & 29.0 & \textcolor{gaincol}{$\mathbf{+3.6}$}~{\scriptsize\textcolor{graytxt}{$[-0.7, +7.9]$}} & \textcolor{gaincol}{$+1.4$}~{\scriptsize\textcolor{graytxt}{$[-2.9, +5.9]$}} \\
8K Online (Diversity-Temporal) & \textbf{34.1} & 31.5 & 31.5 & 30.1 & \textcolor{gaincol}{$+2.5$}~{\scriptsize\textcolor{graytxt}{$[-2.9, +8.3]$}} & $0.0$~{\scriptsize\textcolor{graytxt}{$[-5.1, +5.5]$}} \\
\bottomrule
\end{tabular}%
}
\caption{\textbf{Complete-state $8{,}192$-token online storage accuracy across $26$ \textsc{WorldMemArena} histories.} Under strict streaming eviction with zero deleted-turn reads, raw-history stores match or exceed \textsc{M2A} point estimates, with all four paired $95\%$ CIs spanning zero.}
\label{tab:online_26}
\end{table*}

\begin{table*}[t]
\centering
\small
\setlength{\tabcolsep}{6.4pt}
\renewcommand{\arraystretch}{1.05}
\resizebox{\textwidth}{!}{%
\begin{tabular}{l@{\hspace{12pt}}cc@{\hspace{12pt}}ccc}
\toprule
\textbf{Summarization Agent} & \textbf{\textsc{Mem-Gallery} $\FWrite$} & \textbf{\textsc{MemEye} $\FWrite$} & \textbf{Sample Absent} & \textbf{Weighted Absent} & \textbf{95\% CI} \\[-1.5pt]
\textcolor{graytxt}{\scriptsize $n{=}200$ Sampled of $N{=}3{,}858$} & \textcolor{graytxt}{\scriptsize Pool $N_h$ (Miss / 20)} & \textcolor{graytxt}{\scriptsize Pool $N_h$ (Miss / 20)} & \textcolor{graytxt}{\scriptsize Unweighted (\%)} & \textcolor{graytxt}{\scriptsize Horvitz--Thompson (\%)} & \textcolor{graytxt}{\scriptsize \%} \\
\midrule
\rowcolor{oursbg}
\textsc{M2A}~\venue{ARXIV'26} & 829 {\scriptsize\textcolor{graytxt}{(18 / 20)}} & 82 {\scriptsize\textcolor{graytxt}{(12 / 20)}} & 75.0 & \textcolor{losscol}{$\mathbf{87.3 \pm 6.3}$} & $[75.0,\, 99.6]$ \\
\textsc{Mem0}~\venue{ECAI'25} & 645 {\scriptsize\textcolor{graytxt}{(9 / 20)}} & 98 {\scriptsize\textcolor{graytxt}{(11 / 20)}} & 50.0 & $46.3 \pm 9.9$ & $[27.0,\, 65.6]$ \\
\textsc{MIRIX}~\venue{ARXIV'26} & 550 {\scriptsize\textcolor{graytxt}{(7 / 20)}} & 74 {\scriptsize\textcolor{graytxt}{(6 / 20)}} & 32.5 & $34.4 \pm 9.5$ & $[15.7,\, 53.1]$ \\
\textsc{SimpleMem}~\venue{ICML'26} & 703 {\scriptsize\textcolor{graytxt}{(7 / 20)}} & 86 {\scriptsize\textcolor{graytxt}{(3 / 20)}} & 25.0 & $32.8 \pm 9.6$ & $[13.9,\, 51.7]$ \\
\textsc{A-MEM}~\venue{NEURIPS'25} & 669 {\scriptsize\textcolor{graytxt}{(5 / 20)}} & 122 {\scriptsize\textcolor{graytxt}{(14 / 20)}} & 47.5 & $31.9 \pm 8.4$ & $[15.4,\, 48.4]$ \\
\midrule
\textbf{Overall (5 Summarization Agents)} & \textbf{3,396} {\scriptsize\textcolor{graytxt}{(46 / 100)}} & \textbf{462} {\scriptsize\textcolor{graytxt}{(46 / 100)}} & \textbf{46.0} & $\mathbf{48.4 \pm 3.9}$ & $\mathbf{[40.8,\, 56.0]}$ \\
\bottomrule
\end{tabular}%
}
\caption{\textbf{Automated $32\text{B}$ full-archive omission audit across summarization write failures on \textsc{Mem-Gallery} and \textsc{MemEye}.} Horvitz--Thompson estimates measure the share of write-stage errors absent from both summaries and linked raw records under automated $32\text{B}$ archive inspection.}
\label{tab:app_fwrite}
\end{table*}

\section{Retrieval Audit Details and Controlled Visual Probes}
\label{app:robustness}

\subsection{Within-Subtask Flip Decomposition Across Primary and Held-Out Splits}
For subtask $g$ with $b_g$ improved answers and $c_g$ regressed answers (Section~\ref{sec:subtask_flips}), subtask accuracy reflects only net change $b_g - c_g$ while concealing $2\min(b_g, c_g)$ opposing within-subtask flips.
Summing across subtasks decomposes total changed answers as $b + c = |b - c| + (\sum_g |b_g - c_g| - |b - c|) + \sum_g 2\min(b_g, c_g)$.
Table~\ref{tab:app_flip_decomp} reports this correctness-flip decomposition on the primary $27$-history checkpoint-restricted \WMA\ split of $1{,}411$ queries and on the held-out $56$-history confirmation split of $2{,}987$ queries spanning $25$ domains, of which $15$ shift positive, $5$ tie, and $5$ shift negative. Both splits confirm $76.5\%$ and $83.5\%$ within-subtask cancellation alongside opposing recall-versus-conflict shifts under $A \land B$ and Judge A, with standalone held-out conflict at $-4.8\,\mathrm{pp}$ ($p{=}0.126$), whereas lenient Judge B turns standalone held-out conflict positive ($+5.7\,\mathrm{pp}$) while retaining $+8.8\,\mathrm{pp}$ of history-weighted recall-minus-conflict divergence ($p{=}0.051$).

\begin{table*}[t]
\centering
\small
\setlength{\tabcolsep}{4.6pt}
\renewcommand{\arraystretch}{1.04}
\resizebox{\textwidth}{!}{%
\begin{tabular}{ll@{\hspace{8pt}}cccc@{\hspace{8pt}}ccc}
\toprule
\textbf{System} & \textbf{Scope and Judge} & \textbf{Queries} & \textbf{$+b / {-}c$} & \textbf{Flipped} & \textbf{Within-Subtask} & \textbf{Text / Img} & \textbf{Subtask / Item} & \textbf{Recall / Conf.} \\[-1.5pt]
\textcolor{graytxt}{\scriptsize vs.\ \textsc{Text-RAG}} & \textcolor{graytxt}{\scriptsize Evaluation Slice} & \textcolor{graytxt}{\scriptsize $N$} & \textcolor{graytxt}{\scriptsize Counts} & \textcolor{graytxt}{\scriptsize \% of $N$} & \textcolor{graytxt}{\scriptsize Cancel (\%)} & \textcolor{graytxt}{\scriptsize Acc.\ (\%)} & \textcolor{graytxt}{\scriptsize Oracle (\%)} & \textcolor{graytxt}{\scriptsize Subtask $\Delta$ (pp)} \\
\midrule
\multicolumn{9}{l}{\textit{\textbf{Primary 27-History Audit Split on 8B Query-Time WorldMemArena}}} \\
\rowcolor{oursbg}
\textsc{LiteReopen} & 12 Categories ($A \land B$) & 1,411 & $+151 / {-}142$ & 20.8 & \textbf{76.5} & 36.3 / 36.9 & 39.1 / 47.0 & \textcolor{gaincol}{$+14.3$} / \textcolor{losscol}{$-13.9$} \\
\textsc{LiteReopen} & 11 Named ($A \land B$) & 1,185 & $+126 / {-}122$ & 20.9 & 74.2 & 37.7 / 38.1 & 40.6 / 48.4 & \textcolor{gaincol}{$+14.3$} / \textcolor{losscol}{$-13.9$} \\
\textsc{LiteReopen} & 12 Categories (Judge A) & 1,411 & $+154 / {-}144$ & 21.1 & \xmark & 36.7 / 37.4 & \xmark & \textcolor{gaincol}{$+14.3$} / \textcolor{losscol}{$-13.0$} \\
\textsc{LiteReopen} & 12 Categories (Judge B) & 1,411 & $+165 / {-}139$ & 21.5 & \xmark & 57.8 / 59.6 & \xmark & \textcolor{gaincol}{$+12.5$} / \textcolor{losscol}{$-8.3$} \\
\midrule
\textsc{MuRAG} & 12 Categories ($A \land B$) & 1,411 & $+172 / {-}147$ & 22.6 & \textbf{70.2} & 36.3 / 38.1 & 40.5 / 48.5 & \textcolor{gaincol}{$+16.1$} / \textcolor{losscol}{$-11.1$} \\
\textsc{MuRAG} & 11 Named ($A \land B$) & 1,185 & $+139 / {-}126$ & 22.4 & 68.7 & 37.7 / 38.8 & 41.8 / 49.5 & \textcolor{gaincol}{$+16.1$} / \textcolor{losscol}{$-11.1$} \\
\textsc{MuRAG} & 12 Categories (Judge A) & 1,411 & $+172 / {-}148$ & 22.7 & \xmark & 36.7 / 38.4 & \xmark & \textcolor{gaincol}{$+16.1$} / \textcolor{losscol}{$-11.1$} \\
\textsc{MuRAG} & 12 Categories (Judge B) & 1,411 & $+179 / {-}142$ & 22.7 & \xmark & 57.8 / 60.4 & \xmark & \textcolor{gaincol}{$+14.3$} / \textcolor{losscol}{$-1.9$} \\
\midrule
\multicolumn{9}{l}{\textit{\textbf{Held-Out 56-History Confirmation Split (25 Domains, Pre-Locked)}}} \\
\rowcolor{oursbg}
\textsc{LiteReopen} & 12 Categories ($A \land B$) & 2,987 & $+305 / {-}272$ & 19.3 & \textbf{83.5} & 32.2 / 33.3 & 34.3 / 42.4 & \textcolor{gaincol}{$+8.2$} / \textcolor{losscol}{$-4.8$} \\
\textsc{LiteReopen} & 11 Named ($A \land B$) & 2,469 & $+260 / {-}233$ & 20.0 & 81.9 & 33.3 / 34.3 & 35.6 / 43.8 & \textcolor{gaincol}{$+8.2$} / \textcolor{losscol}{$-4.8$} \\
\textsc{LiteReopen} & 12 Categories (Judge A) & 2,987 & $+306 / {-}275$ & 19.5 & 82.6 & 32.8 / 33.9 & 35.1 / 43.1 & \textcolor{gaincol}{$+8.6$} / \textcolor{losscol}{$-4.8$} \\
\textsc{LiteReopen} & 12 Categories (Judge B) & 2,987 & $+353 / {-}246$ & 20.1 & 75.1 & 53.4 / 56.9 & 57.6 / 65.2 & \textcolor{gaincol}{$+15.1$} / \textcolor{gaincol}{$+5.7$} \\
\bottomrule
\end{tabular}%
}
\caption{\textbf{Within-subtask flip cancellation, post-hoc static subtask versus item oracle ceilings, and three-judge stability on $8\text{B}$ query-time \textsc{WorldMemArena}.} Query-pooled Recall/Conflict shifts are $+8.2/{-}4.8\,\mathrm{pp}$ under $A \land B$ (history-weighted divergence $+12.5\,\mathrm{pp}$, $p = 0.0061$) and $+15.1/{+}5.7\,\mathrm{pp}$ under lenient Judge B (history-weighted divergence $+8.8\,\mathrm{pp}$, $p = 0.051$).}
\label{tab:app_flip_decomp}
\end{table*}

\subsection{Image-Load Factorial, Selective Reopening, and Legibility Probes}
Tables~\ref{tab:app_mc_probe1}, \ref{tab:app_cf_probe2}, and \ref{tab:app_lazy_gate} detail the controlled visual retrieval experiments summarized in Sections~\ref{sec:conflict_probes}--\ref{sec:legibility_probes} and Figure~\ref{fig:conflict_mech}.
In Table~\ref{tab:app_mc_probe1}, crossing text pools with zero, retrieved, and contemporaneous unrelated images across $220$ visual-recall and memory-conflict queries isolates multi-image response shortening from visual content gain. The $220$-item double dissociation holds across consensus, Judge A, and Judge B at $p \le 0.0009$, and every new bare ``No''/``No.'' reply preserves gold negation polarity while omitting correction clauses.
For example, item \texttt{wma::\allowbreak eb\_alfred\_\allowbreak complex\_\allowbreak instruction\_01::\allowbreak cp03\_q03} asks \emph{``Once the faucet had been turned on at the sink, it stayed off, didn't it?''} with gold reference \emph{``That is not correct... the faucet was on and the sink area had running water. Later it was turned off.''} Text-only \textsc{C3} answers \emph{``No. The faucet was turned on (as seen in image S08:T14, where water is flowing), and later turned off (S10:T17, S24:T47)...''} and passes both judges with $A{=}1, B{=}1$, whereas attaching five retrieved frames in \textsc{C4} or unrelated frames in \textsc{C5} collapses the reply to bare \emph{``No.''} with $A{=}0, B{=}1$, which our abstention gate avoids by keeping the non-abstaining \textsc{C3} pass.
In Table~\ref{tab:app_cf_probe2}, pre-testing single-image and single-text readability across $75$ conflict pairs and three vision-language backbones separates small-detail legibility ceilings from update phrasing and prompt order.
Table~\ref{tab:app_lazy_gate} reports training-free abstention-gated image retrieval, where raw frames are attached only when the text-only pass abstains for insufficient detail.

\begin{table*}[t]
\centering
\small
\setlength{\tabcolsep}{4.8pt}
\renewcommand{\arraystretch}{1.04}
\resizebox{\textwidth}{!}{%
\begin{tabular}{ll@{\hspace{10pt}}ccc@{\hspace{10pt}}cccc}
\toprule
\multirow{2}{*}{\textbf{Condition / Contrast}} & \multirow{2}{*}{\textbf{Text Pool and Visual Input}} & \multicolumn{3}{c@{\hspace{10pt}}}{\textbf{Visual Fact Recall (112 Queries)}} & \multicolumn{4}{c}{\textbf{Memory Conflict (108 Queries)}} \\
\cmidrule(lr){3-5} \cmidrule(lr){6-9}
 & & \textbf{Acc.} & \textbf{Words} & \textbf{Abst.} & \textbf{Acc.} & \textbf{Words} & \textbf{Bare ``No.''} & \textbf{Abst.} \\
\midrule
\multicolumn{9}{l}{\textit{\textbf{Controlled Retrieval-Pool and Unrelated-Image Arms (1,320 Runs, 8B Qwen3-VL)}}} \\
\textsc{C1} {\scriptsize\textcolor{graytxt}{(Text Baseline)}} & \textsc{Text-RAG} top-12, 0 images & 32.1 & 13.6 & 29 & 53.7 & 23.5 & 26 & 10 \\
\textsc{C3} {\scriptsize\textcolor{graytxt}{(Paired Text)}} & \textsc{LiteReopen} top-15, 0 images & 30.4 & 10.6 & 36 & \textbf{54.6} & \textbf{24.7} & \textbf{24} & 10 \\
\textsc{C2} {\scriptsize\textcolor{graytxt}{(Text + Images)}} & \textsc{Text-RAG} top-12 + 2--5 retrieved frames & \textbf{45.5} & 14.9 & 8 & 41.7 & 17.4 & 44 & 11 \\
\textsc{C4} {\scriptsize\textcolor{graytxt}{(Paired + Images)}} & \textsc{LiteReopen} top-15 + 2--5 retrieved frames & 40.2 & \textbf{16.3} & \textbf{6} & 38.9 & 18.4 & 43 & 10 \\
\textsc{C6} {\scriptsize\textcolor{graytxt}{(Text + Unrel.)}} & \textsc{Text-RAG} top-12 + 2--5 unrelated frames & 24.1 & 13.1 & 46 & 40.7 & 16.3 & 47 & 13 \\
\textsc{C5} {\scriptsize\textcolor{graytxt}{(Paired + Unrel.)}} & \textsc{LiteReopen} top-15 + 2--5 unrelated frames & 19.6 & 14.4 & 43 & 35.2 & 16.2 & 44 & 14 \\
\midrule
\multicolumn{9}{l}{\textit{\textbf{History-Weighted Causal Contrasts ($\Delta_{\text{hist}}$ across $G = 27$; Query-Pooled Dissociation $+25.6$ pp)}}} \\
Generic Load ($\textsc{C5} - \textsc{C3}$) & Unrelated frames minus text-only & \multicolumn{3}{c@{\hspace{10pt}}}{\textcolor{losscol}{$-10.7^*$}~{\scriptsize\textcolor{graytxt}{$[-19.0, -2.7]$}}} & \multicolumn{4}{c}{\textcolor{losscol}{$-19.4^{**}$}~{\scriptsize\textcolor{graytxt}{$[-30.2, -9.3]$}}} \\
Visual Content ($\textsc{C4} - \textsc{C5}$) & Retrieved minus matched unrelated frames & \multicolumn{3}{c@{\hspace{10pt}}}{\textcolor{gaincol}{$\mathbf{+20.5^{**}}$}~{\scriptsize\textcolor{graytxt}{$[+14.2, +27.3]$}}} & \multicolumn{4}{c}{$+3.7$~{\scriptsize\textcolor{graytxt}{$[-2.8, +10.3]$}}} \\
$2 \times 2$ Image Main Effect & Attached frames across \textsc{C1}--\textsc{C4} & \multicolumn{3}{c@{\hspace{10pt}}}{\textcolor{gaincol}{$+12.3^*$}~{\scriptsize\textcolor{graytxt}{$[+3.6, +20.9]$}}} & \multicolumn{4}{c}{\textcolor{losscol}{$-13.9^*$}~{\scriptsize\textcolor{graytxt}{$[-24.5, -4.6]$}}} \\
\rowcolor{oursbg}
\textbf{Double Dissociation} & $\Delta_{\text{hist}}(\text{Visual Recall}) - \Delta_{\text{hist}}(\text{Conflict})$ & \multicolumn{7}{c}{\textcolor{gaincol}{$\mathbf{+26.4^{**}}$}~{\scriptsize\textcolor{graytxt}{$[+13.3, +39.6]$ ($p = 0.0009$; $2{\times}2$ main gap $+26.1^{**}$; content gap $+16.9^{**}$)}}} \\
\bottomrule
\end{tabular}%
}
\caption{\textbf{Controlled $220$-question retrieval-pool and unrelated-image load factorial on query-time \textsc{WorldMemArena}.} Attaching up to five frames---$94$ five-, $11$ four-, $1$ three-, and $2$ two-frame cases on conflict---shortens conflict replies from $24.7$ to $18.4$ words and raises bare ``No''/``No.'' denials $1.8\times$ from $24$ to $43$, explaining $87.1\%$ of \textsc{C4} conflict splits ($^*$cluster $p < 0.05$, $^{**}p < 0.005$).}
\label{tab:app_mc_probe1}
\end{table*}

\begin{table*}[t]
\centering
\small
\setlength{\tabcolsep}{5.4pt}
\renewcommand{\arraystretch}{1.04}
\resizebox{\textwidth}{!}{%
\begin{tabular}{l@{\hspace{12pt}}cc@{\hspace{12pt}}cc@{\hspace{12pt}}cc}
\toprule
\multirow{2}{*}{\textbf{Condition / History-Weighted Contrast}} & \multicolumn{2}{c@{\hspace{12pt}}}{\textbf{\textsc{Qwen3-VL-8B} (900 Runs)}} & \multicolumn{2}{c@{\hspace{12pt}}}{\textbf{\textsc{Qwen3-VL-32B} (900 Runs)}} & \multicolumn{2}{c}{\textbf{\textsc{InternVL3-8B} (900 Runs)}} \\
\cmidrule(lr){2-3} \cmidrule(lr){4-5} \cmidrule(lr){6-7}
 & \textbf{All 75} & \textbf{Readable 38} & \textbf{All 75} & \textbf{Readable 40} & \textbf{All 75} & \textbf{Readable 33} \\
\midrule
\multicolumn{7}{l}{\textit{\textbf{Single-Modality Readability and $2 \times 2 \times 2$ Conflict Arms (Last / First Position, \%)}}} \\
Solo Image / Solo Text Control & 50.7 / 100.0 & 100.0 / 100.0 & 54.7 / 98.7 & 100.0 / 100.0 & 44.0 / 100.0 & 100.0 / 100.0 \\
Image-Latest Neutral (Last / First) & 36.0 / 36.0 & 68.4 / 71.1 & 34.7 / 38.7 & 60.0 / 67.5 & 30.7 / 21.3 & 63.6 / 48.5 \\
Text-Latest Neutral (Last / First) & 86.7 / 81.3 & 73.7 / 65.8 & 72.0 / 64.0 & 50.0 / 42.5 & 84.0 / 76.0 & 66.7 / 51.5 \\
Image-Latest Explicit Update (Last / First) & 48.0 / 53.3 & 76.3 / 84.2 & 49.3 / 50.7 & 80.0 / 82.5 & 34.7 / 28.0 & 69.7 / 63.6 \\
Text-Latest Explicit Update (Last / First) & 98.7 / 94.7 & 97.4 / 89.5 & 94.7 / 93.3 & 95.0 / 90.0 & 96.0 / 86.7 & 90.9 / 72.7 \\
\midrule
\multicolumn{7}{l}{\textit{\textbf{History-Weighted Latest-State Contrasts ($\Delta_{\text{hist}}$ in pp, $G = 7$; $G = 6$ on InternVL3-8B Readable 33)}}} \\
Solo-Image Readability Gap (Img $-$ Txt) & \textcolor{losscol}{$\mathbf{-50.6^*}$} & $0.0$ & \textcolor{losscol}{$\mathbf{-45.1^*}$} & $0.0$ & \textcolor{losscol}{$\mathbf{-55.3^*}$} & $0.0$ \\
\rowcolor{oursbg}
Overall Modality Preference (Img $-$ Txt) & \textcolor{losscol}{$-48.3^*$} & $\mathbf{-22.9}$ {\scriptsize\textcolor{graytxt}{(n.s.)}} & $-39.3$ & $\mathbf{-17.6}$ {\scriptsize\textcolor{graytxt}{(n.s.)}} & \textcolor{losscol}{$-54.8^*$} & $\mathbf{-9.5}$ {\scriptsize\textcolor{graytxt}{(n.s.)}} \\
Neutral-Phrasing Modality Gap (Img $-$ Txt) & \textcolor{losscol}{$-49.7^*$} & $-19.4$ {\scriptsize\textcolor{graytxt}{(n.s.)}} & $-33.0$ & $-5.8$ {\scriptsize\textcolor{graytxt}{(n.s.)}} & \textcolor{losscol}{$-51.9^*$} & $-4.1$ {\scriptsize\textcolor{graytxt}{(n.s.)}} \\
Explicit State-Update Phrasing (Exp $-$ Neu) & \textcolor{gaincol}{$\mathbf{+13.6^*}$} & \textcolor{gaincol}{$\mathbf{+14.1^*}$} & \textcolor{gaincol}{$\mathbf{+18.5^*}$} & \textcolor{gaincol}{$\mathbf{+27.1^*}$} & \textcolor{gaincol}{$\mathbf{+8.5^*}$} & \textcolor{gaincol}{$\mathbf{+16.1^*}$} \\
Recency Prompt Order (Last $-$ First) & $-0.5$ & $-1.6$ & $+0.6$ & $+1.6$ & \textcolor{gaincol}{$+8.0^*$} & $+12.9$ \\
\bottomrule
\end{tabular}%
}
\caption{\textbf{Single-modality legibility and $75$-pair $2{\times}2{\times}2$ cross-modal conflict probe across three VLM backbones and $12$ arms, including two solo and two bridge controls at $900$ runs per VLM.} Restricting to pairs where both modalities pass solo readability leaves no statistically significant modality gap at $p \ge 0.25$ ($^*$exact $2^G$ sign-flip $p < 0.05$).}
\label{tab:app_cf_probe2}
\end{table*}

\begin{table*}[t]
\centering
\small
\setlength{\tabcolsep}{4.8pt}
\renewcommand{\arraystretch}{1.04}
\resizebox{\textwidth}{!}{%
\begin{tabular}{lc@{\hspace{8pt}}cc@{\hspace{10pt}}ccc@{\hspace{10pt}}cc}
\toprule
\textbf{Evaluation Slice} & \textbf{Queries} & \textbf{Img Calls} & \textbf{Token} & \textbf{Text-Only} & \textbf{Always-Img} & \textbf{On-Demand} & \textbf{$\Delta$ vs.\ Text} & \textbf{$\Delta$ vs.\ Always} \\[-1.5pt]
\textcolor{graytxt}{\scriptsize \textsc{Qwen3-VL-8B} ($A \land B$)} & \textcolor{graytxt}{\scriptsize $N$ ($G$)} & \textcolor{graytxt}{\scriptsize \%} & \textcolor{graytxt}{\scriptsize Ratio} & \textcolor{graytxt}{\scriptsize Acc.\ (\%)} & \textcolor{graytxt}{\scriptsize Acc.\ (\%)} & \textcolor{graytxt}{\scriptsize Acc.\ (\%)} & \textcolor{graytxt}{\scriptsize pp [95\% CI]} & \textcolor{graytxt}{\scriptsize pp [95\% CI]} \\
\midrule
\multicolumn{9}{l}{\textit{\textbf{Controlled 220-Query WorldMemArena Probe}}} \\
Visual Fact Recall & 112 {\scriptsize\textcolor{graytxt}{(27)}} & 32.1 & $0.86\times$ & 30.4 & 40.2 & \textbf{42.9} & \textcolor{gaincol}{$+12.5^{**}$}~{\scriptsize\textcolor{graytxt}{$[+6.4, +18.9]$}} & $+2.7$~{\scriptsize\textcolor{graytxt}{$[-6.2, +11.4]$}} \\
Memory Conflict & 108 {\scriptsize\textcolor{graytxt}{(27)}} & 9.3 & \xmark & 54.6 & 38.9 & \textbf{57.4} & $+2.8$~{\scriptsize\textcolor{graytxt}{$[0.0, +5.9]$}} & \textcolor{gaincol}{$\mathbf{+18.5^{**}}$}~{\scriptsize\textcolor{graytxt}{$[+7.1, +30.4]$}} \\
\rowcolor{oursbg}
\textbf{Pooled 220-Item Probe} & \textbf{220} {\scriptsize\textcolor{graytxt}{(27)}} & \textbf{20.9} & \xmark & 42.3 & 39.5 & \textbf{50.0} & \textcolor{gaincol}{$\mathbf{+7.7^{**}}$}~{\scriptsize\textcolor{graytxt}{$[+4.5, +11.5]$}} & \textcolor{gaincol}{$\mathbf{+10.5^{*}}$}~{\scriptsize\textcolor{graytxt}{$[+3.2, +18.0]$}} \\
\midrule
\multicolumn{9}{l}{\textit{\textbf{Held-Out WorldMemArena Confirmation (56 Histories)}}} \\
\rowcolor{oursbg}
\textbf{All Held-Out Queries ($A \land B$)} & \textbf{2,987} {\scriptsize\textcolor{graytxt}{(56)}} & \textbf{21.2} & $\mathbf{0.68\times}$ & 32.2 & 33.3 & \textbf{35.0} & \textcolor{gaincol}{$\mathbf{+2.8^{**}}$}~{\scriptsize\textcolor{graytxt}{$[+2.0, +3.6]$}} & \textcolor{gaincol}{$\mathbf{+1.7^{*}}$}~{\scriptsize\textcolor{graytxt}{$[+0.2, +3.1]$}} \\
All Held-Out (Judge A / Judge B) & 2,987 {\scriptsize\textcolor{graytxt}{(56)}} & 21.2 & $0.68\times$ & 32.8 / 53.4 & 33.9 / 56.9 & \textbf{35.7 / 57.9} & \textcolor{gaincol}{$+2.8^{**} / +4.5^{**}$} & \textcolor{gaincol}{$+1.8^{*}$} / $+0.9$ \\
Visual Fact Recall & 232 {\scriptsize\textcolor{graytxt}{(56)}} & 20.7 & $0.68\times$ & 40.5 & 48.7 & \textbf{49.6} & \textcolor{gaincol}{$+9.1^{**}$}~{\scriptsize\textcolor{graytxt}{$[+4.8, +13.8]$}} & $+0.9$~{\scriptsize\textcolor{graytxt}{$[-4.2, +6.0]$}} \\
Visual Search & 229 {\scriptsize\textcolor{graytxt}{(56)}} & 42.4 & $0.88\times$ & 27.9 & \textbf{35.8} & \textbf{35.8} & \textcolor{gaincol}{$+7.9^{**}$}~{\scriptsize\textcolor{graytxt}{$[+4.4, +11.5]$}} & $0.0$~{\scriptsize\textcolor{graytxt}{$[-3.6, +3.5]$}} \\
Memory Conflict & 228 {\scriptsize\textcolor{graytxt}{(56)}} & 16.2 & $0.62\times$ & 41.7 & 36.8 & \textbf{45.6} & \textcolor{gaincol}{$+3.9^{**}$}~{\scriptsize\textcolor{graytxt}{$[+1.3, +6.9]$}} & \textcolor{gaincol}{$\mathbf{+8.8^{**}}$}~{\scriptsize\textcolor{graytxt}{$[+4.4, +13.1]$}} \\
Dynamic Update & 227 {\scriptsize\textcolor{graytxt}{(56)}} & 6.6 & $0.53\times$ & 31.3 & 24.7 & \textbf{32.2} & $+0.9$~{\scriptsize\textcolor{graytxt}{$[0.0, +2.2]$}} & \textcolor{gaincol}{$+7.5^{*}$}~{\scriptsize\textcolor{graytxt}{$[+1.3, +13.8]$}} \\
\midrule
\multicolumn{9}{l}{\textit{\textbf{Conversational, Visual-Detail, and Long-Stream Suites}}} \\
\textsc{Mem-Gallery} & 1,560 {\scriptsize\textcolor{graytxt}{(18)}} & 15.5 & \xmark & \textbf{53.7} & 51.6 & 53.5 & $-0.3$~{\scriptsize\textcolor{graytxt}{$[-1.0, +0.6]$}} & $+1.9$~{\scriptsize\textcolor{graytxt}{$[0.0, +3.6]$}} \\
\textsc{MemLens-32K} & 175 {\scriptsize\textcolor{graytxt}{(175)}} & 41.7 & \xmark & 38.9 & 42.9 & \textbf{43.4} & \textcolor{gaincol}{$+4.6^{**}$}~{\scriptsize\textcolor{graytxt}{$[+1.7, +8.0]$}} & $+0.6$~{\scriptsize\textcolor{graytxt}{$[-4.0, +5.1]$}} \\
\textsc{MemLens-128K} & 175 {\scriptsize\textcolor{graytxt}{(175)}} & 46.9 & \xmark & 34.3 & 38.3 & \textbf{40.6} & \textcolor{gaincol}{$+6.3^{**}$}~{\scriptsize\textcolor{graytxt}{$[+2.9, +10.3]$}} & $+2.3$~{\scriptsize\textcolor{graytxt}{$[-3.4, +8.0]$}} \\
\textsc{MemEye} {\scriptsize\textcolor{graytxt}{(MCQ + Open)}} & 638 {\scriptsize\textcolor{graytxt}{(7)}} & 12.9 & \xmark & 38.6 & \textbf{48.1} & 41.7 & $+3.1$~{\scriptsize\textcolor{graytxt}{$[+1.2, +5.0]$}} & $-6.4$~{\scriptsize\textcolor{graytxt}{$[-10.0, -1.3]$}} \\
\bottomrule
\end{tabular}%
}
\caption{\textbf{Zero-parameter abstention-gated image retrieval on \textsc{Qwen3-VL-8B}.} \textbf{Token Ratio} sums pass-1 text read tokens across all queries plus pass-2 multimodal read tokens on triggered queries relative to $1.00\times$ \textbf{Always-Img} ($^*p < 0.05$, $^{**}p < 0.01$).}
\label{tab:app_lazy_gate}
\end{table*}

\section{Reasoning Audit Details and Causal State-Chain Controls}
\label{app:state_chain}

On checkpoint-restricted \WMA\ in Section~\ref{sec:stage_storage}, $41.9\%$, or $591$ of $1{,}411$ minimal gold-evidence sets, consist solely of textless screenshot turns.
Whereas Figure~\ref{fig:stage_diag}a uses the primary \CFour\ minimal-gold runs at $29.98\%$ accuracy, or $423/1{,}411$, Figure~\ref{fig:stage_diag}b and Table~\ref{tab:app_chain_fuse} compare three strictly paired direct ground-truth history conditions across all $1{,}411$ queries on \mbox{Qwen3-VL-8B} within $\Beff \le 8{,}192$, up to $8$ gold images, and zero post-cutoff turns. First, fresh minimal annotated gold turns average $303.7$ text tokens and $2.21$ images, scoring $29.41\%$ with $96.0\%$ agreement and $\kappa{=}0.905$ against primary \CFour. Second, completed multi-turn state-transition histories expand each gold turn with adjacent pre-cutoff dialogue and action turns within the session prefix, averaging $1{,}474.6$ text tokens and $4.36$ images. Third, irrelevant pre-cutoff padding matches state chains within $2.07$ mean text tokens at $1{,}472.6$ and $99.3\%$ exact image counts at $4.35$ images.
Completed state-transition histories lift ground-truth accuracy by $+10.4\,\mathrm{pp}$ over minimal turns and $+6.4\,\mathrm{pp}$ over matched irrelevant padding while cutting context-sensitivity counts in half, yet $69.2\%$ to $82.7\%$ of end-to-end errors across all ten active systems still persist.

\begin{table*}[t]
\centering
\small
\setlength{\tabcolsep}{5.2pt}
\renewcommand{\arraystretch}{1.04}
\resizebox{\textwidth}{!}{%
\begin{tabular}{l@{\hspace{10pt}}cccccc}
\toprule
\textbf{Ground-Truth Reference (1,411 Queries)} & \textbf{Bare Turns} & \textbf{+ Irrel.\ Hist.} & \textbf{+ Causal Chain} & \textbf{Chain $-$ Bare} & \textbf{Chain $-$ Irrel.} & \textbf{Same-Hist.\ $\Delta$} \\[-1.5pt]
\textcolor{graytxt}{\scriptsize \textsc{Qwen3-VL-8B} Query Cutoff ($G{=}27$)} & \textcolor{graytxt}{\scriptsize 2.2 Imgs (\%)} & \textcolor{graytxt}{\scriptsize 4.4 Imgs (\%)} & \textcolor{graytxt}{\scriptsize 4.4 Imgs (\%)} & \textcolor{graytxt}{\scriptsize pp [95\% CI]} & \textcolor{graytxt}{\scriptsize pp [95\% CI]} & \textcolor{graytxt}{\scriptsize Chain$-$Irrel ($n{=}684$)} \\
\midrule
\rowcolor{oursbg}
\textbf{Consensus ($A \land B$)} & 29.4 & 33.5 & \textbf{39.8} & \textcolor{gaincol}{$\mathbf{+10.4^{**}}$}~{\scriptsize\textcolor{graytxt}{$[+7.2, +13.3]$}} & \textcolor{gaincol}{$\mathbf{+6.4^{**}}$}~{\scriptsize\textcolor{graytxt}{$[+3.4, +9.4]$}} & \textcolor{gaincol}{$\mathbf{+10.8^{**}}$} \\
Individual Judges (Judge A / Judge B) & 30.0 / 44.5 & 33.9 / 53.0 & \textbf{40.5 / 60.7} & \textcolor{gaincol}{$+10.4^{**} / +16.2^{**}$} & \textcolor{gaincol}{$+6.5^{**} / +7.7^{**}$} & \textcolor{gaincol}{$+11.0^{**} / +10.5^{**}$} \\
\midrule
\textbf{System Reasoning Error Ceiling} & \textbf{Total Errors} & \textbf{Bare $\FUse/E$} & \textbf{Irrel.\ $\FUse/E$} & \textbf{Chain $\FUse/E$} & \textbf{Feasible Bound} & \textbf{Context Sens.} \\[-1.5pt]
\textcolor{graytxt}{\scriptsize Paired Persistent Errors Under Gold} & \textcolor{graytxt}{\scriptsize $E$} & \textcolor{graytxt}{\scriptsize \%} & \textcolor{graytxt}{\scriptsize \%} & \textcolor{graytxt}{\scriptsize \%} & \textcolor{graytxt}{\scriptsize Chain $[L, U]$ (\%)} & \textcolor{graytxt}{\scriptsize Bare $\to$ Chain} \\
\midrule
\multicolumn{7}{l}{\textit{\textbf{Source-Preserving Retrievers and Context Window}}} \\
\textsc{FullCtx} {\scriptsize\textcolor{graytxt}{(Unclipped \CFour)}} & 908 & 83.3 & 81.6 & 79.5 & $[38.1,\, 93.5]$ & $239 \to 123$ \\
\textsc{Text-RAG} & 899 & 81.4 & 79.3 & 77.4 & $[37.5,\, 94.4]$ & $263 \to 152$ \\
\textsc{UniversalRAG}~\venue{ACL'26} & 882 & 82.3 & 81.9 & 80.3 & $[36.3,\, 96.3]$ & $269 \to 139$ \\
\rowcolor{oursbg}
\textsc{LiteReopen} & 890 & 81.9 & 81.6 & \textbf{80.3} & $[36.9,\, 95.4]$ & $266 \to 134$ \\
\rowcolor{oursbg}
\textsc{MuRAG} & 874 & 82.7 & 81.5 & \textbf{82.7} & $[35.7,\, 97.1]$ & $272 \to 126$ \\
\midrule
\multicolumn{7}{l}{\textit{\textbf{Summarization Agents}}} \\
\textsc{SimpleMem}~\venue{ICML'26} & 961 & 81.4 & 78.7 & 75.5 & $[41.5,\, 88.3]$ & $213 \to 118$ \\
\textsc{M2A}~\venue{ARXIV'26} & 965 & 80.5 & 78.4 & 75.8 & $[41.8,\, 88.0]$ & $218 \to 114$ \\
\textsc{MIRIX}~\venue{ARXIV'26} & 1,022 & 80.7 & 77.1 & 74.0 & $[45.0,\, 83.1]$ & $170 \to 92$ \\
\textsc{A-MEM}~\venue{NEURIPS'25} & 1,020 & 78.6 & 76.3 & 72.2 & $[44.9,\, 83.2]$ & $193 \to 108$ \\
\textsc{Mem0}~\venue{ECAI'25} & 1,078 & 77.9 & 74.8 & 69.2 & $[47.9,\, 78.8]$ & $154 \to 97$ \\
\bottomrule
\end{tabular}%
}
\caption{\textbf{Paired causal state-chain completion versus bare gold sets and matched irrelevant padding on $8\text{B}$ \textsc{WorldMemArena}.} All three gold arms share paired minimal-gold runs within $\Beff \le 8{,}192$ and up to $8$ gold images ($^{**}p < 0.001$).}
\label{tab:app_chain_fuse}
\end{table*}

Table~\ref{tab:app_collider_audit} further audits why conditioning evaluation denominators on a single $4.4$-image reference ($y_\varnothing{=}0, y_{\text{raw}}{=}1$) distorts multimodal comparisons. Both $544$-item \texttt{ChainEv} and $447$-item \texttt{IrrelCtx} ($p{=}0.082$) inflate \LiteReopen\ minus \TextRAG\ from $+0.64\,\mathrm{pp}$ overall to $+5.15\,\mathrm{pp}$ solely via their $324$-item multi-image-tolerant overlap ($+8.95\,\mathrm{pp}$, $p{=}0.018$). By contrast, the $220$ items admitted uniquely by causal chain completion yield $-0.45\,\mathrm{pp}$ ($+28/{-}29$ flips, $p{=}1.00$), while the $100$ bare-solvable items dropped by \texttt{ChainEv}---of which $43.0\%$ are reference $A{=}0, B{=}1$ terse splits---favor $0$-image \TextRAG\ by $-11.00\,\mathrm{pp}$ under consensus versus $+1.00\,\mathrm{pp}$ under lenient Judge B.
Moreover, $y_{\mathrm{raw}}{=}1$ filtering deletes $99.1\%$--$100\%$ of \texttt{Memory Boundary}, keeping only $0$--$1$ of $112$ items while retaining $78.5\%$ ($84/107$) of \texttt{Fact Retrieval}. Our union envelope ($\text{bare} \lor \text{chain}$), covering $671/1{,}411 = 47.6\%$ overall and $644/1{,}379 = 46.7\%$ of $N_0$, restores dropped bare-solvable items ($+2.64\,\mathrm{pp}$, $p{=}0.23$) without altering reference-free $\NMG$.

\begin{table*}[t]
\centering
\small
\setlength{\tabcolsep}{4.8pt}
\renewcommand{\arraystretch}{1.03}
\resizebox{\textwidth}{!}{%
\begin{tabular}{l@{\hspace{10pt}}cc@{\hspace{10pt}}ccc@{\hspace{10pt}}cc}
\toprule
\textbf{Paired \textsc{WorldMemArena} Stratum ($G{=}27$)} & \textbf{Items} & \textbf{Chain Imgs} & \textbf{\textsc{Lite} $-$ \textsc{Text} ($A{\land}B$)} & \textbf{$+b / {-}c$} & \textbf{95\% Cluster CI ($p$)} & \textbf{Judge B $\Delta$} & \textbf{$A{=}0, B{=}1$ Splits} \\[-1.5pt]
\textcolor{graytxt}{\scriptsize Prior-Free Decomposition ($N_0{=}1{,}379$, $E_1{=}32$)} & \textcolor{graytxt}{\scriptsize $n$} & \textcolor{graytxt}{\scriptsize Mean} & \textcolor{graytxt}{\scriptsize pp} & \textcolor{graytxt}{\scriptsize Flips} & \textcolor{graytxt}{\scriptsize 20k Draws} & \textcolor{graytxt}{\scriptsize Lenient (pp)} & \textcolor{graytxt}{\scriptsize \textsc{Text} / \textsc{Lite} / Ref (\%)} \\
\midrule
All Queries (Full Aligned Benchmark) & 1,411 & 4.36 & $+0.64$ & $+151/{-}142$ & $[{-}1.5,\, {+}3.0]$ {\scriptsize(0.63)} & $+1.84$ & $21.5 / 22.7 / 20.9$ \\
Prior-Correct Queries ($y_\varnothing{=}1$; $25/32$ Mem.\ Bound.) & 32 & 2.06 & $-3.12$ & $+1/{-}2$ & $[{-}12.9,\, {+}7.4]$ {\scriptsize(1.00)} & $-3.12$ & $0.0 / 0.0 / 0.0$ \\
\midrule
\texttt{ChainEv} $\cap$ \texttt{IrrelCtx} (Shared 4-Img Tolerant) & 324 & 4.19 & \textcolor{gaincol}{$\mathbf{+8.95^*}$} & $+58/{-}29$ & $[{+}2.0,\, {+}15.3]$ {\scriptsize(0.018)} & $+10.19$ & $8.6 / 9.9 / 0.0$ \\
\texttt{ChainEv} $\setminus$ \texttt{IrrelCtx} (Unique Causal-Chain Gain) & 220 & 3.61 & $\mathbf{-0.45}$ & $+28/{-}29$ & $[{-}8.1,\, {+}7.9]$ {\scriptsize(1.00)} & $-0.91$ & $21.8 / 21.4 / 0.0$ \\
\texttt{IrrelCtx} $\setminus$ \texttt{ChainEv} (Unique Padding Gain) & 123 & 4.34 & $-4.88$ & $+16/{-}22$ & $[{-}13.6,\, {+}4.4]$ {\scriptsize(0.40)} & $-0.81$ & $23.6 / 27.6 / 40.7$ \\
\rowcolor{oursbg}
\texttt{Bare} $\setminus$ \texttt{ChainEv} (Dropped by 4.4-Img Chain) & 100 & 4.42 & \textcolor{losscol}{$\mathbf{-11.00}$} & $+12/{-}23$ & $[{-}21.2,\, {-}1.0]$ {\scriptsize(0.060)} & $\mathbf{+1.00}$ & $21.0 / \mathbf{33.0} / \mathbf{43.0}$ \\
\midrule
Union Envelope (\texttt{Bare} $\lor$ \texttt{ChainEv}, $y_\varnothing{=}0$) & 644 & 4.03 & $+2.64$ & $+98/{-}81$ & $[{-}1.1,\, {+}6.7]$ {\scriptsize(0.23)} & $+4.97$ & $15.1 / 17.4 / 6.7$ \\
\bottomrule
\end{tabular}%
}
\caption{\textbf{Multi-image reference collider audit on $8\text{B}$ \textsc{WorldMemArena}.} Conditional $y_{\mathrm{raw}}{=}1$ filtering on $4.4$-image \texttt{ChainEv} or \texttt{IrrelCtx} excludes multi-image-sensitive items, where \texttt{Bare} $\setminus$ \texttt{ChainEv} shows $43.0\%$ terse splits, and erases $99.1\%$ of \texttt{Memory Boundary} down to $1/112$, inflating \textsc{LiteReopen} $-$ \textsc{Text-RAG} to $+5.15\,\mathrm{pp}$ despite $-0.45\,\mathrm{pp}$ on unique chain-completed items ($^*p < 0.05$).}
\label{tab:app_collider_audit}
\end{table*}

\section{Implementation Specifications, Prompts, and Compute}
\label{app:repro}

\paragraph{Benchmark Splits and Retrieval Configuration.}
Supporting Section~\ref{sec:audit_setup}, an approximately $10\%$ development and $90\%$ test history split yields $18$ test histories with $1{,}560$ queries, $3{,}962$ turns, and $1{,}003$ images on \MemGallery; $7$ of $8$ histories with $638$ paired open/MCQ queries, $848$ turns, and $438$ images on \MemEye; $175$ of $195$ streams covering the same queries across $13{,}426$ turns and $2{,}494$ images on \MemLens-$32\text{K}$ and across $47{,}609$ turns and $9{,}401$ images on \MemLens-$128\text{K}$; and $27$ primary histories with $1{,}411$ checkpoint queries, $6{,}270$ turns, and $1{,}188$ images plus $56$ zero-overlap held-out histories with $2{,}987$ checkpoint queries across $25$ domains on \WMA.
Full $11$-system core comparisons run on \mbox{Qwen3-VL-8B}, complemented by $8$-system $32\text{B}$ \WMA\ cutoff checks in Table~\ref{tab:wma_32b_cp}, $7$-system $300$-query \mbox{InternVL3-8B} ranking checks in Table~\ref{tab:app_robust}, and $3$-VLM $75$-pair conflict factorials in Table~\ref{tab:app_cf_probe2}.
Under our matched envelope, the seven note-consuming systems---\TextRAG, \LiteReopen, \texttt{Mem0}, \AMEM, \texttt{SimpleMem}, \texttt{M2A}, and \texttt{MIRIX}---share one cached $\Mbase$ visual note per image turn prompted for $\le 60$ words under an $80$-token generation cap, paired with raw dialogue truncated at $6{,}000$ characters per session input in session-level LLM writers, while \FullCtx, \texttt{MuRAG}, and \texttt{UniversalRAG} index raw turns and images directly.
At query time, text stores retrieve top-$12$ units via FP32 \mbox{BGE-M3} cosine similarity, using $0.7\text{ dense} + 0.3\text{ BM25}$ in \texttt{SimpleMem} and up to two $1$-hop neighbors per top-$5$ seed in \AMEM; multimodal stores retrieve top-$15$ units by equal-weighted \mbox{BGE-M3} and \mbox{Qwen3-VL-Emb-8B} similarity, while \texttt{M2A} dereferences up to $2$ raw turns per top-$8$ semantic unit and \texttt{UniversalRAG} routes across text, image, and multimodal indices.
For visual slots, \LiteReopen\ selects up to $\Bimg = 5$ deduplicated frames from a top-$25$ pool via \mbox{SigLIP-SO400M} diversity-recency scoring with $\lambda_{\text{dup}} = 0.75$ and $\lambda_{\text{rec}} = 0.05$ tuned on the $10\%$ development split, while other multimodal baselines use greedy top-$\Bimg$ selection within $\Beff(\Ctx, q) \le 8{,}192$.

\paragraph{Prompt Templates, Statistical Inference, and Hardware.}
\begin{itemize}[leftmargin=*,itemsep=1pt,topsep=1pt]
\item \textbf{Self-Generated Visual Note ($\Mbase$):} \emph{``Summarize this image concisely in \textup{\texttt{<= 60}} words for a long-term visual memory index. Explicitly list: (1) key entities/brands/objects, (2) exact visible text/numbers/colors/positions, and (3) current visual state. Be purely factual.''}
\item \textbf{Answer Generation Prompt:} \emph{``You are a precise multimodal assistant answering a question from the provided memory context (chronological text records and labeled visual evidence images). Carefully inspect every attached image, its ID, and its timestamp. When a newer authoritative observation or explicit update supersedes an older record, always trust the latest valid state. Only respond with INSUFFICIENT\_EVIDENCE if the memory contains NO relevant information or image for the queried entity/event at all; otherwise provide your best grounded, concise answer.''}
\item \textbf{Blind Dual-Judge Prompt:} \emph{``You are a strict, impartial scientific evaluator grading whether a candidate model answer is semantically consistent with the gold reference answer given the question. Ignore formatting/phrasing differences, but require factual, numerical, visual-attribute, and state-currency accuracy. If the gold answer indicates the question is unanswerable / missing evidence, grade CORRECT only if the candidate explicitly abstains or states insufficient evidence. Output ONLY a single word: CORRECT or INCORRECT.''}
\end{itemize}
Closed-form tasks use deterministic exact grading; open-ended responses require consensus between \mbox{Qwen3-VL-32B} and \mbox{InternVL3-8B} after deterministic abstention and normalized exact-match checks.
History-clustered sign-flip $p$-values use exact $2^G$ enumeration for $G \le 12$ and $20{,}000$ Monte Carlo draws otherwise, with $10{,}000$ draws in upstream Tables~\ref{tab:app_cap_2x2} and~\ref{tab:online_26}; we pair them with $20{,}000$-draw cluster bootstrap $95\%$ CIs, using $10{,}000$ draws in Tables~\ref{tab:app_cap_2x2} and~\ref{tab:online_26}, Horvitz--Thompson stratified analytical SEs in Table~\ref{tab:app_fwrite}, and Holm step-down adjustment.
Primary runs executed at $T = 0.0$ with \texttt{seed=42}, maximum resolution $512 \times 28^2$ pixels, and FP32 similarity on NVIDIA \mbox{A100-SXM4-80GB} GPUs running \texttt{bfloat16} \texttt{vLLM 0.10.2}, \texttt{PyTorch 2.8.0+cu128}, and \texttt{transformers 4.55.2}.

\end{document}